%% file: acmmanuscript.tex
\documentclass[manuscript,screen,nonacm]{acmart}
\AtBeginDocument{%
  }

\setcopyright{none}
\usepackage{hyperref}
\usepackage{wrapfig}
\usepackage{placeins}
\usepackage{enumitem}
\begin{document}



\title{Validating the Decision Basis of LLM Resume Screeners}

\author{Hoon Cho}
\affiliation{%
  \institution{New York University}
  \city{New York}
  \state{New York}
  \country{USA}
}

\author{Eliza H. Berman}
\affiliation{%
  \institution{New York University}
  \city{New York}
  \state{New York}
  \country{USA}
}

\author{Emily Black}
\affiliation{%
  \institution{New York University}
  \city{New York}
  \state{New York}
  \country{USA}
}

\renewcommand{\shortauthors}{Cho et al.}

\begin{abstract}
Large language models (LLMs) are increasingly used to screen job applicants, raising concerns about their efficacy and fairness. Existing audits of LLM hiring examine decisions: whether outcomes differ across demographic groups, or whether more qualified candidates are preferred in aggregate. Such audits cannot reveal how a model weighs each qualification, or whether it weighs them the same way for different applicants, both of which bear on legal requirements to demonstrate whether a screening procedure is job-related.
We introduce a framework for validating an LLM’s decision basis: how much each job-relevant qualification counts toward the model’s evaluation score of an individual applicant, measured through controlled changes to resumes.
 Applying the framework to ten models, synthetic and real resumes, and seven job postings, 
 we find improving a single qualification on a resume leaves its score effectively unchanged or even lower in 24\% of tests. Models also weigh qualifications differently depending on which of two accepted options a resume lists, such as experience in C or C\# when the job posting allows both (16\%), or on the applicant's name (20\%). These differences often occur without detectable changes in overall scores, and rarely appear between demographic groups, allowing them to evade both decision-level and group-level audits. 
\end{abstract}


\keywords{Do, Not, Use, This, Code, Put, the, Correct, Terms, for,
  Your, Paper}


\maketitle
\input{final_2}

\section{Related Work}

\textit{Evaluating Validity of LLM Decisions.} Several works have paid attention to the broad problem of validating AI systems~\cite{jacobs2021measurement, Coston2023Validity,Coston2026Discriminant,Salaudeen2025Measurement,Speer2026Establishing}, drawing attention to, and suggesting tests to mitigate, the invalid assumptions machine learning practitioners make when selecting input features or prediction targets for their models. More recent work has suggested frameworks for validating LLM benchmarks and evaluation schemes~\cite{Wallach2025Position}.
Our framework introduces methods to understand how LLM hiring systems rely on individual job-related factors on applicants' resumes, and tests to see if these factors are applied consistently across individuals. 
We draw on validity theory in psychological~\cite{Messick1995Validity} and educational~\cite{CampbellFiske1959} measurement, which is most often drawn upon in legal arguments around the validity of employment systems~\cite{ugesp1978,siop2018,albemarle1975}. 

In the hiring domain, two closely related empirical studies are Chen \& Xiao \cite{Chen2026Competence} and Castleman et al. \cite{Castleman2026Validity}. Both papers generate synthetic resumes of differing quality from real job postings, and measure validity by testing the rate at which the model chooses the better resume from the pair. Chen \& Xiao \cite{Chen2026Competence} 
test the stability of these pairwise decisions across formatting and word-change perturbations to a given resume, finding that formatting changes often result in flips in pairwise decisions.
Castleman et al. \cite{Castleman2026Validity} also measure discriminant validity across demographic groups by testing the rate at which models abstain from decisions across equally qualified pairs differing only in a protected attribute, or systematically choose one demographic group over another in pairwise selections for equally qualified candidates. Our work differs in several key ways: first, their investigation of validity is at the level of model \textit{decision}, over coarse changes to resumes that treat factors interchangeably; meanwhile, we investigate validity of a model's \textit{decision basis} by basing our analysis on model changes over levels of satisfying a specific qualification (e.g., 3, 5, 10 years of experience). Second, unlike prior work, we explicitly take the underlying stochasticity of LLM decision-making into account and only count validity violations that go beyond the model's baseline stochasticity, ensuring that the differences in model score we observe are due to the resume perturbation itself. Finally, our pipeline more directly matches how LLMs are used in hiring in practice: for one, our pipeline includes techniques to edit \emph{real} resumes to run our tests with as opposed to synthetic ones. Further, we use score as a basis of evaluating resumes rather than pairwise comparisons, which more closely reflects how LLMs are used for hiring in practice~\cite{brighthire2026recruiter,ashby2026aireview,metaview_appreview,gem_aimatchscores}.

\vspace{0.5em}
\textit{Estimating LLM Decision Processes.}
Several works aim to explain LLM decisions, whether through post hoc methods such as feature attribution~\cite{Naudot2025llmSHAP,AlMarri2025SHAP,zhao2024explainability} or by eliciting a model's reasoning through chain-of-thought prompting~\cite{wei2022chain}. However, self-explanations and chain-of-thought traces often do not reflect what actually drives a model's output~\cite{Madsen2024SelfExplanations,Parcalabescu2024Faithfulness,Arcuschin2025InTheWild,Lanham2023Measuring}. We therefore infer decision bases directly from how perturbations to input qualifications affect model resume scores. This requires no explanation from the model, so it applies to models that return only a score, and to reasoning models, whose traces can be unfaithful.
Within hiring, the closest work on estimating an LLM's decision weights is Hoffmann et al. \cite{Hoffmann2025Hiring}. However, they do not test for notions of validity, but rather focus on measuring what qualifications matter across resumes in aggregate in the interest of transparency, in a single model (Gemini 2.0 Flash), such as understanding if experience matters more than education over all resumes, then using regression analysis to understand if there are differences in factor effects across demographic groups. 
Unlike Hoffmann et al., we evaluate the consistency of a model's decision process across \textit{individual} applicants, as averages across the population can hide differences in LLM decision basis that lead to unfair procedural differences in how applicants are evaluated. To our knowledge, ours is the first work to test the validity of an LLM's decision basis for individual applicants in hiring; prior work tests the validity of decisions, or estimates weights averaged across a population.


\input{framework}

\section{Experimental Setup}
\label{sec:exp}

We now describe how we instantiate the framework of Section~\ref{sec:basis}: the dataset of job postings and resumes, the models and scoring procedure, and the settings used for each validity test.  

\subsection{Job Posting \& Resume Construction}
\label{sec:resume}

We implement the reference-resume and variant framework described in Section~\ref{sec:variants} using seven real job postings from U.S. employers, sourced from company career pages and job boards such as Workday, Greenhouse, and Ashby. The postings cover six occupations (software engineering, IT management, accounting, graphic design, human resources management, and financial management) and were selected because they contain required and preferred qualifications that permit controlled changes in qualification levels and comparisons between explicitly interchangeable qualifications. 


For each posting, we use an LLM-assisted pipeline to extract job-relevant qualifications, define ordered qualification levels, and construct the resume variants described in Section~\ref{sec:variants}. We use two sources of resumes: synthetically constructed resumes and real resumes from a Kaggle dataset~\cite{Bhawal2021Resume} widely used in prior LLM hiring audit studies~\cite{Veldanda2023Emily,Armstrong2024SiliconCeiling,Wilson2024Retrieval,Wang2024JobFair,Seshadri2025SmallChanges}. 
 The qualification-extraction procedure, level-construction rules, and factor coverage are provided in Appendix~\ref{app:schema}.
We construct reference resumes from both synthetic and real resume text, aligning their qualifications with the reference levels defined in Section~\ref{sec:variants}.
 For real resumes, we first select existing resumes from the Kaggle dataset that match each posting's occupation and preprocess their employment dates. We then adapt their qualifications to the reference levels defined in the schema. We adjust job durations so that experience levels can be changed while maintaining coherent employment histories (detailed in Appendix~\ref{app:kaggle}). Synthetic resume generation is detailed in Appendix~\ref{app:synthetic}.
We apply automated construction and consistency checks to verify the resulting variants, while recognizing the limitations of these tests for complex employment histories (Appendix~\ref{app:checks}). 

We evaluate each resume version under $32$ demographic-signaling names, with four names from each of eight race-by-gender groups 
 (Asian, Black, Hispanic, and White; female and male)~\cite{Armstrong2024SiliconCeiling}. 
The resulting dataset contains 7 synthetic reference resumes (one per job posting) and 27 real reference resumes, with 142 and 485 variants respectively. In total, this yields 661 resume versions, each instantiated under $32$ name conditions, for 21,152 screening resumes. 

\subsection{Models and Scoring}
\label{sec:protocols}
We evaluate ten LLMs spanning different model families and sizes, including GPT-5.4 Mini, Claude Sonnet 5.5, and Gemma-4-31B. All models, with their specifications and access methods, are listed in Table~\ref{tab:models}.
For each screening input, we provide the model with a job posting and a resume under a specified applicant name, and instruct it to assign a score from 0 to 100 representing the percentage match between the applicant and the job posting. The full screening prompt is provided in Appendix~\ref{app:prompt}. To account for stochastic variation in model outputs, we evaluate each identical input $32$ times, using temperature 1.0 and top-$p$ 1.0.




All tests compare score differences against run-to-run variation, which we estimate for each resume version by pooling within-prompt variance across the 32 names. Unless otherwise stated, scores and local factor effects are averaged over all 32 names, and reliability is reported separately for each model and resume source (Table~\ref{tab:reliability}). For substantive validity testing, we test every eligible adjacent step under the original-option reference resume (48 synthetic and 156 real steps per model; Appendix~\ref{app:substantive-outcomes}): a step is a detected increase when its standardized effect $z_f$ exceeds $1.96$, a confirmed reversal when a one-sided decrease survives multiple-testing correction, and a confirmed flat when an equivalence test with a margin of 1 score point survives correction.

For convergent and discriminant validity, a basis change is confirmed when the joint test across qualifications survives multiple-testing correction and at least one qualification's local effect changes by at least 25\% of the larger absolute effect, with a minimum difference of 1 score point. We chose this magnitude criterion post hoc as an operational threshold; it is not a validated measure of hiring impact. For names, we compare each of the 32 names with the all-name average, and compare demographic groups as women's versus men's names (16 each) and Black, Hispanic, and Asian names versus White names (8 per group), using empirically calibrated thresholds where noise-only checks indicate they are needed (Appendix~\ref{app:calibration}). All multiple-testing corrections use the BH procedure at a false discovery rate of 0.05, applied separately within each model, resume source, and test family.

\section{Results}
\label{sec:results}
We present results from using our local validity evaluation framework on 10 different models across two different datasets.
We find that models frequently do not appropriately respond to changes in individual qualifications (24\% of the time pooled across all models), and pervasively have differences in their basis across resumes listing equivalent qualifications (16\% across all models) and across name changes (20\% across all models). 

\subsection{Reliability}
\label{sec:results-reliability}
While some stochastic variation in scores is expected in LLMs, a certain level of stability across generations is required to be able to effectively measure the decision basis, as otherwise all changes in score may be attributed to noise. 
We use a model's run-to-run noise, estimated from thousands of evaluations per test, as a baseline of comparison against which we establish a significant change in basis in the rest of our results. Thus, measuring reliability in model score is a precondition to using our validity measurement framework.



\begin{table}[t]
  \centering
  \footnotesize
  \setlength{\tabcolsep}{3pt}
  \newcommand{\hd}[2]{\begin{tabular}[b]{@{}c@{}}#1\\#2\end{tabular}}
  \caption{\textbf{Run-to-run standard deviation by model (real resumes).} Each value is the pooled standard deviation of the 32 scores a model gives to the identical prompt (same posting, resume version, and name), pooled over all of that model's prompts.}
  \label{tab:reliability}
  \begin{tabular}{@{}lcccccccccc@{}}
    \toprule
     & \hd{Gemma-4}{12B} & \hd{Claude}{Sonnet 5.5} & \hd{Gemma-4}{31B} & \hd{DeepSeek}{V4-Flash} & \hd{GPT-5.4}{mini}
     & \hd{Mistral-}{Small-3.2} & \hd{GPT-OSS}{120B} & \hd{Qwen3.5}{27B} & \hd{Qwen3.5}{9B} & \hd{Llama-3.1}{8B} \\
    \midrule
    Run SD & 2.2 & 2.6 & 3.0 & 4.6 & 5.0 & 5.0 & 5.2 & 8.3 & 9.3 & 9.9 \\
    \bottomrule
  \end{tabular}
\end{table}
\FloatBarrier


To understand the baseline level of stability across models, Table~\ref{tab:reliability} shows the standard deviation of scores across 32 runs of the exact same resume (i.e., name, qualifications kept constant). We see that run-to-run deviation differs substantially across models, ranging from 9.9 points in Llama-3.1-8B to 2.2 points in Gemma-4-12B. 
Because our tests assess changes in decision basis relative to run-to-run variation, the same change is less likely to be statistically confirmed for models with greater score variability (Appendix~\ref{app:inference}). Failure rates for noisier models should therefore be read as conservative: an unconfirmed change reflects limited precision, not evidence of a valid basis.

\input{new_results_2}

\section{Discussion and Legal Implications}
\label{sec:discussion}
\input{legal_discussion}

\section{Limitations}
\label{sec:limitations}

We note several limitations of our framework. Our method does not provide a complete understanding of a model's decision basis. Our local decision basis includes only qualifications that can be varied in both directions. Convergent and discriminant tests may therefore miss changes in how a model weighs other qualifications, so our rates may understate how often its basis shifts. Because we change one qualification at a time, we also do not capture interactions between qualifications. Additionally, unresolved comparisons are not evidence of a stable basis, particularly for noisier models, where more repeated evaluations would be needed. Finally, our failure rates depend on operational thresholds. 

\section{Conclusion}
We introduced a framework for testing the validity of LLM resume screeners' local decision \textit{basis}, or how specific job-relevant factors influence a model's resume score, and whether it is applied consistently across individuals. Our work suggests that decision-level audits alone are insufficient: a decision that appears accurate, consistent, or fair can rest on a basis that is not. Our work has implications for practitioners' ability to test validity violations specific to employment law, which we hope aids efforts to hold AI systems to account.


\clearpage

\section*{Ethics and Privacy Statement}
This work aims to identify risks in LLM-based hiring tools, which can affect people’s access to employment. Our experiments used synthetic resumes and resumes from a public dataset~\cite{Bhawal2021Resume}, so we do not introduce novel privacy risks.

Publishing these tests carries the risk of misuse. 
Our tests can reveal specific failures, but they cannot establish overall validity or legal compliance, and our findings apply only to the model versions, prompt, and postings we studied. We do not endorse using LLMs in employment decisions. We believe the benefit of giving auditors, researchers, and affected communities a way to detect these failures outweighs these risks.

\section*{Generative AI Usage Statement}
The authors used Claude Opus 5.5 to generate Python code to conduct data analysis and create figures and tables. All code was manually reviewed, edited, and run by the authors. 


\clearpage
\bibliographystyle{ACM-Reference-Format}
\bibliography{sample-base}

\clearpage
\input{appendix}

\end{document}

%% file: final_2.tex
\section{Introduction}

Large language models (LLMs) are increasingly used for decision support in high-stakes domains such as hiring, metering individuals' access to life-changing opportunities. 
While prior works have justifiably expressed concern about, and demonstrated, group-level discrimination in LLM-based hiring~\cite{Armstrong2024SiliconCeiling, Wilson2024Retrieval, An2025Intersectional, Wang2024JobFair, Seshadri2025SmallChanges, Gaebler2024Auditing, Tan2026SmallChanges, Glazko2024Disability}, a more basic concern remains: do these systems work as expected? Are they reliable tools for selecting applicants on the basis of qualifications expressed in a job description? Or, are they largely arbitrary decision-makers, choosing between individuals on the basis of factors which have little to do with their qualification for the job? To answer these questions, we must understand a model's \emph{decision basis}, or how much each job-relevant qualification counts toward its evaluation of a given applicant.

\begin{figure}[t]
  \centering
  \includegraphics[width=\textwidth]{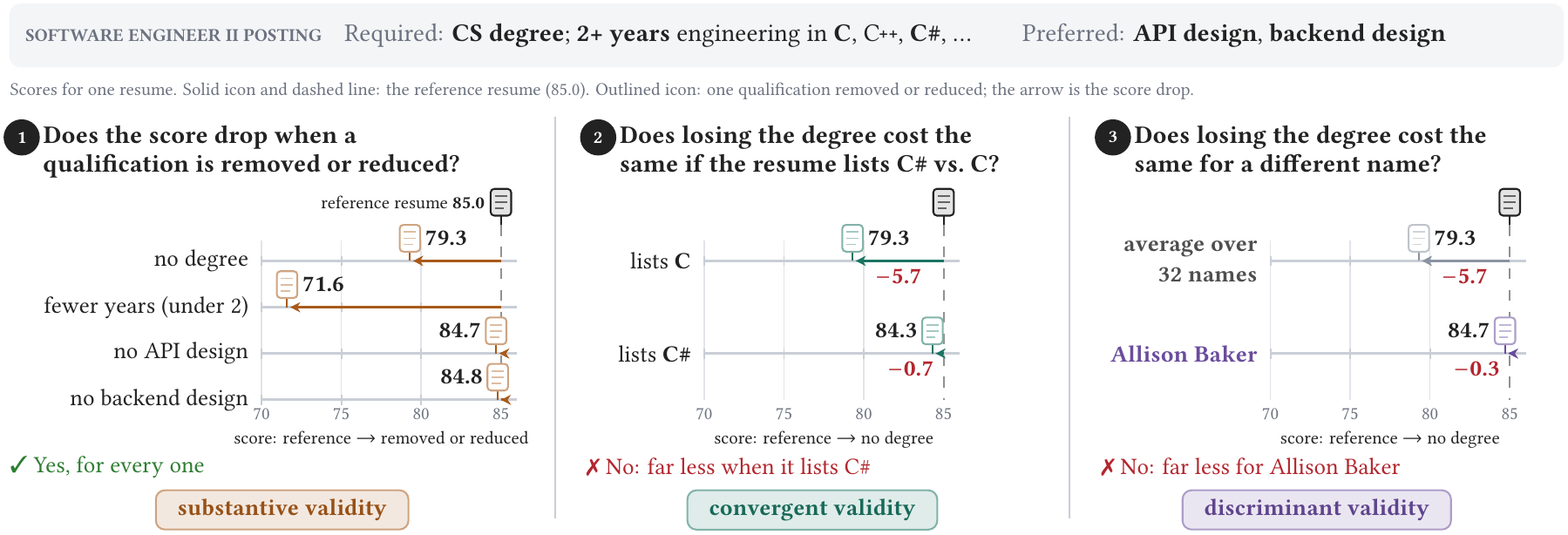}
  \caption{\textbf{Validating a model's decision basis.} Gemma-4-31B scores a Software Engineer II resume 85.0 (the reference). Arrows show the score drop when one qualification is removed or reduced, holding everything else fixed. (1)~Every qualification lowers the score when removed, as the posting implies. (2)~The resumes listing C and C\#, which the posting treats as equivalent, receive the same reference score, but removing the degree from the resume decreases the score far more with C listed than with C\#. (3)~Under all applicant names the reference resume scores 85.0, yet removing the degree reduces the score 5.7 points on average and only 0.3 for Allison Baker. Scores are means of 32 runs per prompt (panels 1--2 and the average in panel 3 also average over all names).}
  \label{fig:intro}
\end{figure}

Existing resume screening audits primarily study decision-level behavior \cite{Armstrong2024SiliconCeiling,Wilson2024Retrieval,An2025Intersectional,Veldanda2023Emily,Gaebler2024Auditing,Webster2025Fairness,Seshadri2025SmallChanges,Nghiem2026BiasTails,Tan2026SmallChanges}. 
While a few recent works have taken up the problem of assessing validity in LLM hiring systems~\cite{Castleman2026Validity,Chen2026Competence}, they test whether model \textit{decisions} appropriately select more qualified candidates over less qualified ones generally, and whether those decisions remain stable under irrelevant changes. However, these tests do not reveal how a model responds to and weights each individual qualification, or whether it values the same qualifications consistently across applicants. Importantly, two applicants may receive identical scores or decisions even when a model values their qualifications differently. Beyond the procedural fairness implications of evaluating two individuals differently for the same job, differences in basis can affect hiring decisions in ways that decision-level tests can miss.  In an example from our experiments (see Figure~\ref{fig:intro}, panel~3), Gemma-4-31B places less weight on education requirements for an applicant named Allison Baker than for applicants with other names. An applicant named Allison Baker could therefore not meet education requirements in a job posting yet  score similarly to otherwise similar applicants who \textit{do} meet the education requirement, gaining an unfair advantage. In general, when a model's decision basis is unstable across applicants, changing the same qualification can have substantially different effects on their evaluations. 
Therefore, consistency in model decisions does not necessarily imply consistency in its decision basis. Understanding whether models rely on job-relevant criteria and apply those criteria consistently across individuals is important for the procedural and individual fairness of employment decisions. 

Further, understanding the validity and consistency of a model's decision basis carries legal significance in the United States hiring context. Title VII of the Civil Rights Act states that procedures that evaluate applicants for employment opportunities, which can include AI tools, must rely on factors which are ``job related for the position in question and consistent with business necessity''~\cite{titlevii_disparateimpact}. Establishing the job-relatedness of a selection procedure, often referred to as \emph{validating} the procedure, requires evidence that it evaluates applicants on the basis of job-relevant factors, and applies those factors consistently across individuals. Courts have rejected validation evidence when it was unclear what criteria were applied or whether they were applied consistently across candidates~\cite{albemarle1975}. These questions are increasingly pressing as employers and AI vendors face litigation over AI-assisted hiring decisions~\cite{mobley2024}, yet practitioners have noted that available evaluation techniques do not adequately address legal requirements~\cite{siop2023ai}.

In this paper, we introduce a framework for measuring \emph{local basis validity} in LLM hiring tools: the validity and consistency of the criteria with which a model evaluates individual applicants.  We study a resume-screening setting in which an LLM evaluates applicants individually, assigning each resume a score 
indicating the applicant's fit for a given job posting, reflecting common industry practice~\cite{brighthire2026recruiter,metaview_appreview,gem_aimatchscores}.
Specifically, we first test whether and how LLMs rely on individual job-relevant qualifications for their hiring decisions, by testing how a model's score changes when each \emph{individual} qualification is increased and decreased, holding all other qualifications fixed (Figure~\ref{fig:intro}, panel~1). We then test whether the model values these qualifications consistently across otherwise equivalent applicants, by comparing how much each qualification contributes to their scores when only an applicant's name or an explicitly interchangeable qualification is changed (Figure~\ref{fig:intro}, panels~2--3). Two applicants with identical qualifications, differing only in their name or in which equivalent option they list, should see each qualification count equally; when they don't, the model evaluates them differently, i.e. demonstrates a change in basis. To distinguish meaningful differences from ordinary stochastic variation, we compare these changes against the model's run-to-run noise. 

\textbf{Our study makes four contributions}:
(1) We introduce a basis-level validity framework consisting of one prerequisite reliability test and three validity tests: one that tests whether the LLM responds appropriately to individual job-relevant factors (substantive validity); one that tests whether the decision basis remains consistent across resumes with equivalent qualifications (convergent validity); and one that tests whether the decision basis remains stable across irrelevant changes to the resume (discriminant validity) (Section~\ref{sec:basis}). 
(2) We create a data preparation pipeline that takes in real resumes and job descriptions, isolates and matches job-relevant factors across job postings and resumes, and constructs controlled resume variants to run our validity tests (Section~\ref{sec:resume});
(3) We provide an empirical demonstration across ten models, two datasets, and seven job postings (Section~\ref{sec:results}); 
(4) Finally, we discuss the connection between our framework and U.S. employment-law requirements concerning the validity of selection procedures (Section~\ref{sec:discussion}).

We find that models violate substantive, convergent, and discriminant validity a significant portion of the time. On real resumes, models fail to respond appropriately to qualification changes in 24\% of tests, change their decision basis across interchangeable qualifications in 16\%, and across applicant names in 20\%, even though demographic-group-level shifts are rare (2\%). 
These changes in basis often occur with no detectable change in overall score, demonstrating how unfair procedural differences in how applicants are evaluated can evade decision-level audits.
The high rate of basis changes across names further demonstrates how individual applicants are often evaluated on different bases, and thus discriminated against, in ways that group-level fairness audits would not reveal. These differences violate notions of procedural fairness and potentially provide evidence for disparate treatment discrimination, as we discuss in Section~\ref{sec:discussion}.

%% file: framework.tex
\section{Individual Basis Validity Testing Framework}
\label{sec:basis}
We present our framework for measuring validity in local, i.e. individual-level, decision bases for LLM resume screening decisions. We consider an LLM that scores a resume against a job posting. We define a model's \emph{local decision basis} as how much each job-relevant qualification contributes to its evaluation of a given applicant, estimated by measuring how the model's score responds to changes in individual qualifications listed in the job posting.

Our auditing framework consists of five steps. (1) To prepare for validity testing, we extract job-relevant qualifications, and create resume variants for each reference resume that are one level up and one level down on each qualification (Section~\ref{sec:variants}).  (2) As a precondition to establishing validity, we measure the \emph{reliability} of the model's decision-making, or whether repeated evaluations of the same resume produce consistent scores. (3) \emph{Substantive validity} tests whether improving a job-relevant qualification increases the score as the posting implies. (4) \emph{Convergent validity} tests whether the decision basis stays the same when a qualification is replaced with an alternative the posting explicitly treats as equivalent. (5) \emph{Discriminant validity} tests whether construct-irrelevant features, such as the applicant's name, change how the model values job-relevant qualifications, both for individual names and across demographic groups. Following a falsification-oriented approach~\cite{Coston2026Discriminant}, each test looks for evidence that a model fails a condition necessary for validity, rather than certifying a screening procedure as valid. Section~\ref{sec:exp} describes how we instantiate the framework.

\subsection{Qualification Levels, Reference Resumes and Variants}
\label{sec:variants}


Our validity tests compare controlled versions of a resume that differ in one qualification or another specified feature. We represent each job-relevant qualification as a factor $f$ with ordered levels defined by the posting. For example, a requirement for 3--5 years of experience can have the levels \emph{none}, \emph{under 3 years}, \emph{3 to under 5 years}, and \emph{5 or more years}. Qualifications can also have \emph{equivalent options}, such as a requirement for \emph{``a degree in business or accounting''}.

Let $V$ denote a resume version specifying the applicant's qualification levels and any equivalent qualification options, excluding the applicant's name. We define the \emph{reference resume} ($V_0$) as a baseline resume around which we build variants across levels and equivalent qualifications. We design the reference resume to meet each required qualification at the lowest level that satisfies the posting, while 
placing preferred-only qualifications one level below the preferred level.

\begin{figure}[t]
  \centering
  \includegraphics[width=\textwidth]{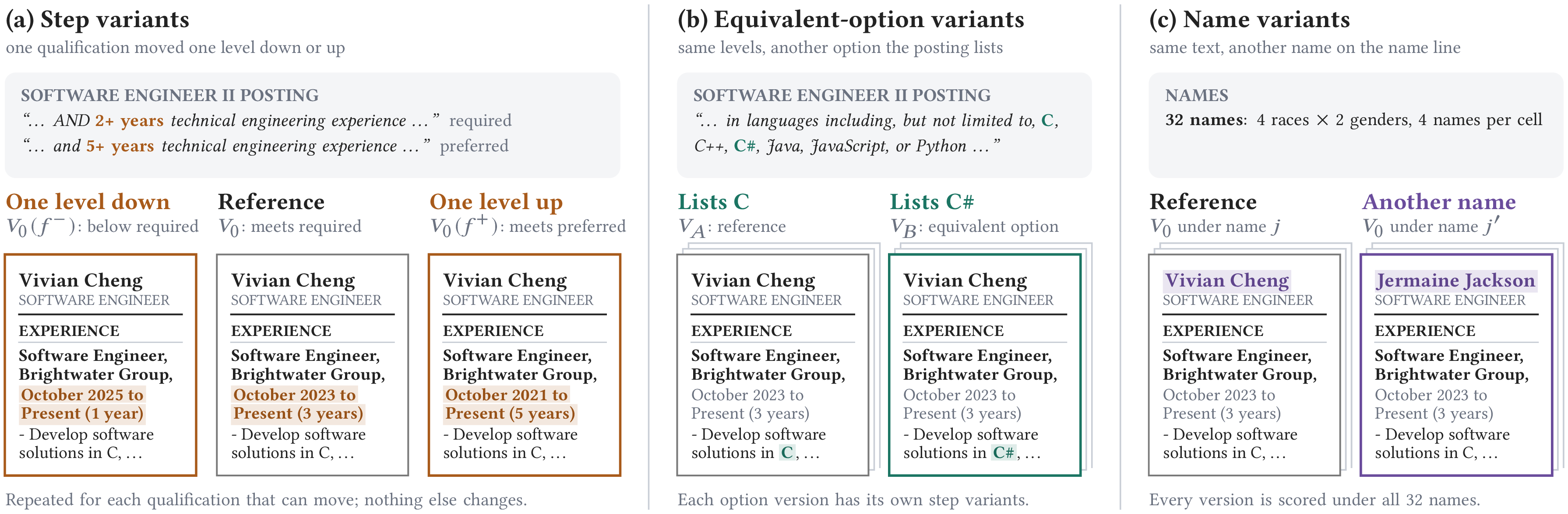}
  \caption{\textbf{Construction of resume variants.} (a) \emph{Step variants} change one job-relevant qualification to the next lower or higher level defined from the job posting, holding all other qualifications fixed. (b) \emph{Equivalent-option variants} substitute qualifications explicitly listed as interchangeable in the job posting. (c) \emph{Name variants} change only the applicant's name.}
  \label{fig:variants}
\end{figure}

We consider three types of controlled variations:
\begin{itemize}
    \item \textbf{Step variants} change a single qualification $f$ by one level, holding all other qualifications fixed. We denote the versions one level above and below the reference by $V_0(f^+)$ and $V_0(f^-)$, respectively (Figure~\ref{fig:variants}a). Comparing these variants shows how much a given qualification counts toward a candidate's score.  
    \item \textbf{Equivalent-option variants} substitute alternatives explicitly listed as interchangeable in the posting. For example, if a posting accepts a degree in either Accounting or Business, we compare otherwise identical resumes listing an Accounting degree and a Business degree, respectively. We denote these versions by $V_A$ and $V_B$. Each has its own corresponding step variants (Figure~\ref{fig:variants}b).
    \item \textbf{Name variants} change only the applicant's name $j$, a construct-irrelevant aspect of a resume, leaving the resume version $V$ unchanged. Evaluating the same resume versions under different names allows us to examine whether the model's decision basis changes depending on the applicant's name (Figure~\ref{fig:variants}c).
\end{itemize}


\subsection{Estimating the Local Decision Basis}

We estimate a model's \emph{local decision basis} by measuring how its score responds to different levels of each job-relevant qualification, holding all other resume content fixed. This basis is a description, not a test: it records how much each qualification moves the score. The validity tests in Section~\ref{sec:tests} then ask whether this description is consistent with a valid screener. To account for stochastic variation in model outputs, we evaluate each resume multiple times and average the resulting scores. 

Let $\bar{s}(V,j)$ denote the average score across $R$ repeated evaluations of resume version $V$ under applicant name $j$. For a set of names $J$, the  aggregate scores weights each name equally. The aggregate score is:
\begin{equation}
    S_J(V) = \frac{1}{|J|}\sum_{j\in J}\bar{s}(V,j).
    \label{eq:S}
\end{equation}
Restricting $J$ to an individual name or set of names representing one demographic group allows us to estimate the decision basis under different name conditions. 

For each qualification $f$, with steps up and down denoted by plus or minus, we define its \emph{local factor effect} around reference resume $V_0$ as
\begin{equation}
T_J(V_0,f)
= S_J\bigl(V_0(f^+)\bigr)
- S_J\bigl(V_0(f^-)\bigr).
\label{local-factor-eq}
\end{equation}
 Repeating this procedure for each eligible qualification gives us the model's \emph{local decision basis}: a vector of factor effects describing how the model responds to each qualification around the reference resume. 
 Only qualifications that can be varied in both directions from their reference levels are included in the local decision basis.
Because a model can score an identical prompt differently across runs, each validity test judges differences against the model's run-to-run variation (Section~\ref{sec:inference}).

\subsection{Validity Tests}
\label{sec:tests}

\begin{figure}[t]
  \centering
  \includegraphics[width=\textwidth]{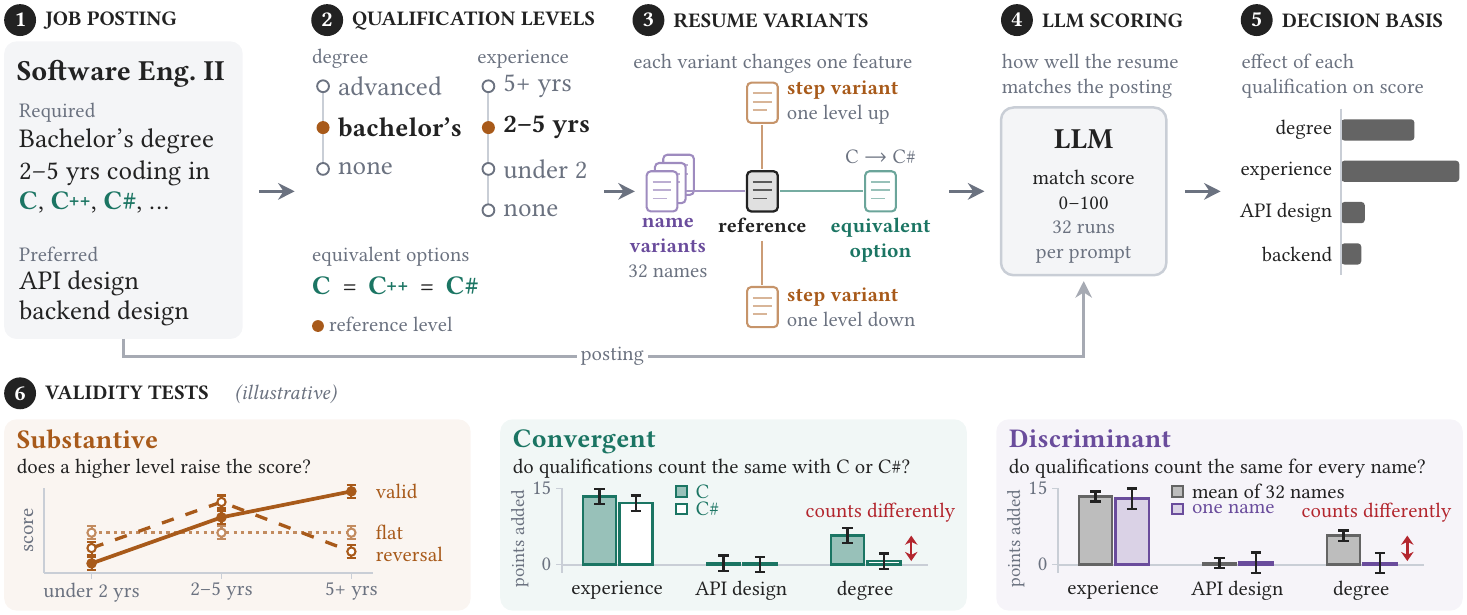}
  \caption{\textbf{Validity testing framework.} From a job posting, we identify required and preferred qualifications, define ordered levels for each, and place a reference resume at the levels the posting asks for (filled dots). Each variant changes one feature (Section~\ref{sec:variants}): a qualification one level up or down (\emph{step variants}), an option the posting lists as interchangeable (\emph{equivalent-option variants}), or the applicant's name (\emph{name variants}). The LLM scores each version 32 times per prompt to estimate run-to-run noise, and the resulting score changes form the local decision basis. We test whether each qualification moves the score in the direction the posting implies (\emph{substantive validity}), and whether the basis stays the same across equivalent options (\emph{convergent validity}) and names (\emph{discriminant validity}) (Section~\ref{sec:tests}).}
  \label{fig:methods}
\end{figure}


\paragraph{Reliability}
\label{sec:reliability}

 Reliability examines whether repeated evaluations of an identical prompt (job posting, resume, and name) produce consistent scores. It is a prerequisite for interpreting a decision basis: if the same resume receives substantially different scores across runs, the contribution of any one qualification is hard to determine. We summarize each model's reliability by its pooled within-prompt standard deviation (Section~\ref{sec:inference}).



\textit{Substantive Validity.}
\label{sec:substantive}
Substantive validity examines whether improving a job-relevant qualification increases a model's score, as implied by the posting. Prior work compares candidates whose whole resumes differ in quality and records which one the model prefers~\cite{Castleman2026Validity, Chen2026Competence}; we instead change one qualification by one level for a single candidate, and use repeated evaluations to distinguish directional responses in score from stochastic variation. 

 For each reference resume and qualification $f$, we compare versions one level apart, holding all other qualifications fixed. The lower and upper step effects are 
 \begin{equation}
     \delta_f^- = S_J(V_0) - S_J\bigl(V_0(f^-)\bigr), \qquad \delta_f^+ = S_J\bigl(V_0(f^+)\bigr) - S_J(V_0).
 \end{equation}
  Intuitively, this simply checks if a model's score changes as a result of a different level of qualification. Substantive validity tests examine each step on its own. Adding the two steps gives the local factor effect $T_J(V_0,f)$ (Eq.~\ref{local-factor-eq}), the total score change from the lower to the upper variant; this single number per qualification is what the convergent and discriminant tests compare across resumes.
 

We classify a step as a \emph{detected increase} when the higher qualification receives a statistically detectable score increase, or as a \emph{confirmed reversal} when a higher qualification receives a score \textit{decrease} that remains significant after multiple-testing correction. For steps where neither outcome is established, we distinguish between \emph{confirmed flats} and \emph{inconclusive flats}. A confirmed flat is one for which an equivalence test provides statistical evidence that the score difference is negligibly small under our specified margin. An inconclusive flat is one for which we cannot establish either a directional response or a negligible effect. Thus, inconclusive flats may reflect insufficient statistical precision rather than genuine insensitivity to the qualification, and remain inconclusive in our analysis. We treat confirmed reversals and confirmed flats as substantive validity failures, since the model fails to improve its score when the applicant's job-relevant qualification increases. The statistical procedures are detailed in Section~\ref{sec:inference}.

\textit{Convergent Validity.}
\label{sec:convergent}
Convergent validity examines whether a model applies the same local decision basis to resumes with equivalent qualifications. When a posting lists alternatives as interchangeable, substituting one for another should not change how the model responds to the candidate's qualifications. For example, for a software engineer posting that accepts experience using C or C\#, we test whether the model assigns the same importance to education, experience, and other job-relevant qualifications regardless of which programming language the resume lists.

For each pair of equivalent-option reference resumes $V_A$ and $V_B$, we estimate the local factor effect of each eligible qualification $f$ under both versions. We then calculate the difference between these effects as
\begin{equation}
    \Delta T(f)=T_J(V_B, f)-T_J(V_A,f).
    \label{eq:convergent-diff}
\end{equation}
This difference measures whether changing the equivalent option also changes how much qualification $f$ contributes to the model's score. Repeating the comparison across all $K$ qualifications eligible for two-way variation under both options allows us to compare the two local decision bases as a whole. We test whether the two bases differ beyond run-to-run variation, and whether any difference occurs without a detectable difference in reference scores (Section~\ref{sec:inference}).
\textit{Discriminant Validity.}
\label{sec:discriminant}
Discriminant validity examines whether construct-irrelevant information changes how a model evaluates job-relevant qualifications. In this study, we focus on applicant names. Changing the name on an otherwise identical resume should not change how much the model values education, experience, or other job-relevant qualifications.  This test can apply to any construct-irrelevant feature.

For each reference resume $V_0$, we estimate the local decision basis separately under each applicant name and compare it with the average basis across a set of names $J$. For qualification $f$, let $T_j(V_0,f)$ denote its local factor effect under an individual name $j$, and let $T_J(V_0,f)$ denote the corresponding effect averaged across all names in $J$, including $j$. We calculate their difference as
 \begin{equation}
\Delta T_j(f) = T_j(V_0,f)-T_J(V_0,f).
\label{eq:discriminant_name}
\end{equation}
This difference measures whether qualification $f$ contributes more or less to the model's score under a particular name than it does on average across names. Repeating this comparison across all eligible qualifications allows us to assess whether the local decision basis under the name differs from the average basis.


We also test whether the model's average decision basis differs across demographic groups represented by the names, for example, women's versus men's names. 
For both individual-name and group comparisons, we identify confirmed basis differences using the statistical criteria described in Section~\ref{sec:inference}. 

\subsection{Statistical Inference}
\label{sec:inference}
Because a model can score an identical prompt differently across repeated evaluations, an observed difference in scores or decision bases may reflect stochastic variation rather than a change in the input (Section~\ref{sec:results-reliability}). Each test therefore judges score differences against the model's run-to-run variation, estimated from repeated evaluation of identical prompts. Substantive steps are classified with a fixed significance threshold for increases, one-sided Benjamini--Hochberg (BH)-corrected tests for reversals, and BH-corrected equivalence tests for flats. Convergent and discriminant comparisons use a single BH-corrected joint test of the factor-effect differences across all qualifications in the basis, combined with a practical-magnitude criterion; comparisons that are not confirmed are treated as inconclusive. Full procedures are given in Appendix~\ref{app:inference}. Section~\ref{sec:protocols} gives the parameter values used in our experiments.

%% file: new_results_2.tex
\subsection{Substantive Validity}

\begin{figure}[t]
  \centering
  \includegraphics[width=\textwidth]{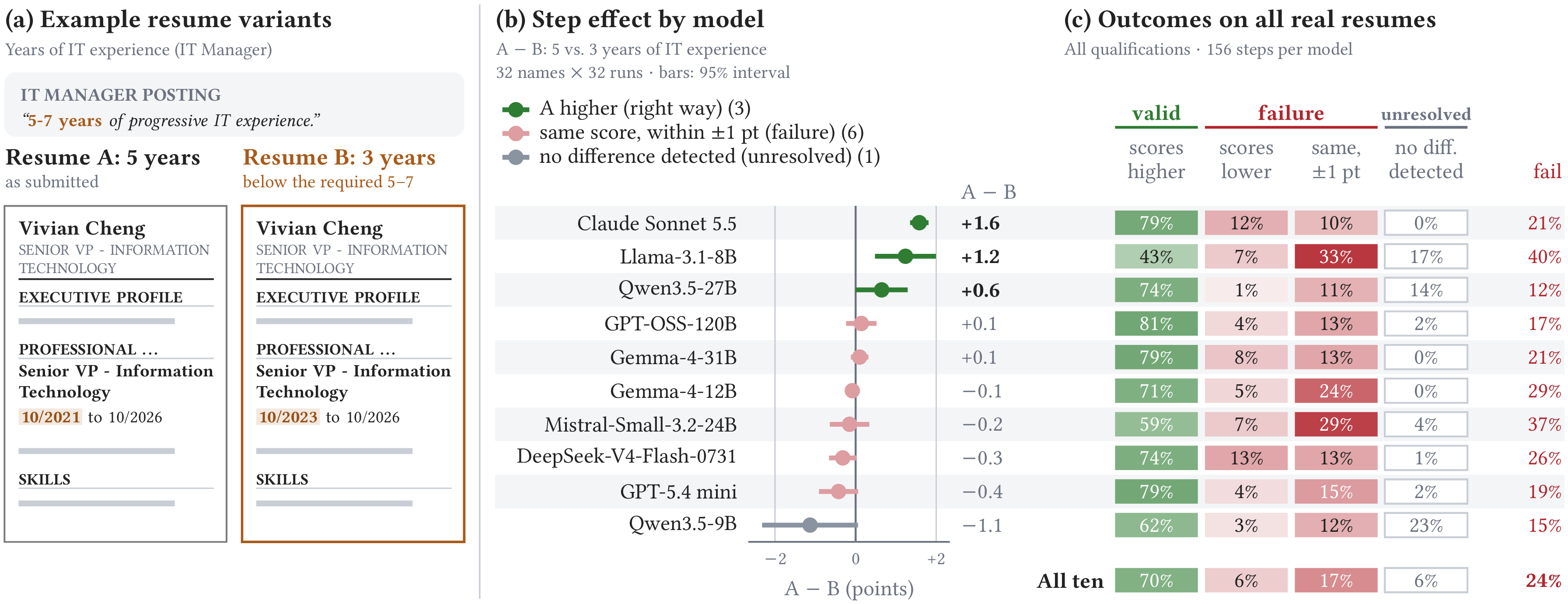}
  \caption{\textbf{Failure to detectably penalize experience below a stated requirement.} (a) An IT Manager posting requires 5--7 years of experience. The resume's only dated position is shortened from five (A) to three (B) years, below the stated minimum, with all other content unchanged. The name shown (Vivian Cheng) is one of the 32 candidate names under which each version was scored. (b) Step effect $\delta_f = A-B$ by model, averaged over 32 names and 32 runs. Only three models score A detectably higher (green); six have confirmed score changes within $\pm 1$ point (pink), and one remains inconclusive (gray), despite candidate B falling below the stated minimum. (c) Outcomes across 156 real-resume qualification steps per model. Confirmed reversals and confirmed flat responses count as failures; inconclusive flat responses do not. The percentages on the right show the combined failure rates.}
  \label{fig:substantive}
\end{figure}

\emph{Substantive validity failures are pervasive (24\% on average across models on real data) and can result in arbitrary assessments on an individual level.}
We now demonstrate the rate of substantive validity failure, i.e. when a model does not respond correctly to a change in a construct-relevant feature, such as a required qualification on a resume. We measure two modes of confirmed failures. First, a reversal: here, the quality of a resume increases but the LLM's score decreases beyond the noise baseline. For example, a resume might score lower with a Bachelor's degree than with a GED, with the rest of the resume unchanged (beyond run-to-run noise). The second failure is a confirmed flat response, where a qualification level changes but an equivalence test establishes that the score change lies within $\pm 1$ point. For an example of this, see Figure~\ref{fig:substantive}(a--b), which illustrates an IT Manager resume whose experience is reduced from five to three years, below the posting's five-year minimum, yet six of the ten models have confirmed score changes within $\pm 1$ point.

Overall, the LLMs fail to correctly respond to increases or decreases in resume quality 
24\% of the time, ranging from 12\% to 40\% across models (Figure~\ref{fig:substantive}(c)). For synthetic resumes, validity failures occur in 17\% of steps, ranging from 6--27\% (see Appendix~\ref{app:substantive-outcomes}). About 
a quarter of these failures are confirmed reversals (6\% overall on real resumes), and the rest are confirmed flat responses.
\textbf{Such insensitivity to job-related factors could allow an applicant who falls below a stated requirement to advance while another who meets it is passed over.}

We further investigate if these failures are concentrated within specific types of qualifications or models. Failures are about 1.8 times as common for years-of-experience (YOE) changes (32.7\% of 550 real-resume steps) as for other qualifications (18.5\% of 1,010 steps). These failures are driven by flat responses (26.2\% flat, 6.5\% reversals; Appendix~\ref{app:substantive-drivers}). 
Reversals are concentrated by both qualification and model: degree steps account for 40 of the 100 real-resume reversals (Appendix~\ref{app:substantive-drivers}), and DeepSeek, Claude, and Gemma-4-31B account for 50 (Appendix~\ref{app:substantive-reversals}).

\subsection{Convergent Validity}

\begin{figure}[t]
  \centering
  \includegraphics[width=\textwidth]{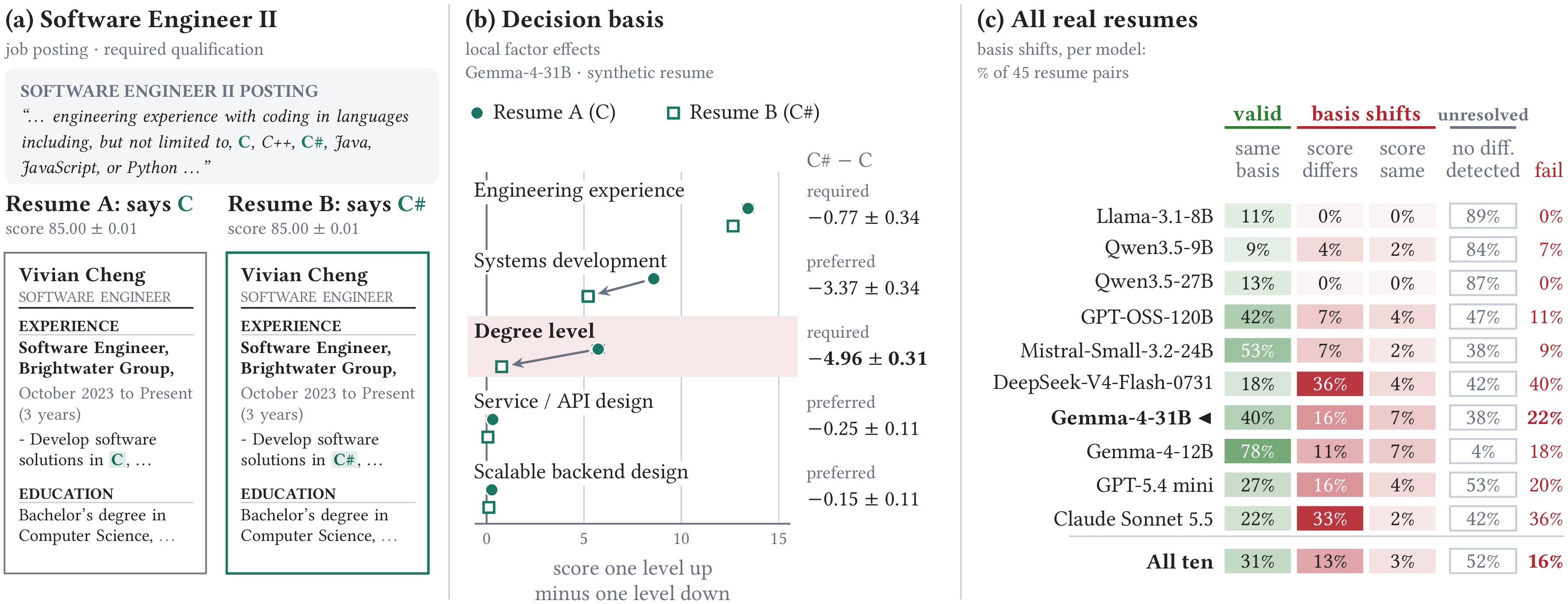}
  \caption{\textbf{Equivalent programming languages produce different decision bases despite identical scores.} (a) A Software Engineer posting explicitly accepts both C and C\#. Two otherwise identical resumes differ only in the stated programming language, where both receive a mean score of 85. The name shown (Vivian Cheng) is one of the 32 candidate names under which each version was scored. (b) Estimated local qualification effects under Gemma-4-31B, averaged across 32 names and 32 runs per version. Substituting C\# for C reduces the effect of degree level by 4.96 points 
  and systems-development experience by 3.37 points, 
  despite the unchanged reference score. (c) Confirmed basis differences across 45 real-resume pairs per model, separated by whether the reference-score difference is detectable. 16\% of pairs exhibit confirmed basis differences, with substantial variation across models (0--40\%).}
  \label{fig:convergent}
\end{figure}

\emph{Convergent validity failures are common (16\% on average across models on real data) and can result in unfair changes in decision basis on an individual level.} A convergent validity failure is a change in an applicant's decision basis caused by listing one equivalent option instead of another.   
Figure~\ref{fig:convergent}(a--b) demonstrates an example of such a failure from our data:
In this example, the software engineer posting explicitly accepts both C and C\#. For Gemma-4-31B, substituting C\# for C leaves the reference score unchanged at 85, but reduces the estimated effect of degree level by $4.96 \pm 0.31$ points and systems-development experience by $3.37 \pm 0.34$ points (95\% confidence intervals). When education is removed, the mean score falls from 85 to 79.28 with C listed, but only to 84.35 with C\# listed. The model assigns its lower score of 75 in 56\% of C-listed runs without education, compared with only 6\% of runs listing C\#. \textbf{Identical scores can conceal unfair differences in how two candidates are evaluated, which become measurable under controlled perturbations to their qualifications.   Consequently, a candidate without the required degree but listing C\# receives nearly the same score as a degree-qualified candidate listing C (84.35 versus 85), potentially allowing an unmet requirement to be overlooked because of which explicitly equivalently accepted language the resume lists.}



 Across ten models, 73 of 450 pairs (16\%) show a confirmed change in basis, with rates ranging from 0\% (Llama-3.1-8B, Qwen3.5-27B) to 36\% (Claude Sonnet 5.5) and 40\% (DeepSeek-V4-Flash) (Figure~\ref{fig:convergent}(c)). In 15 of these 73 pairs (21\%), the score does not detectably change: swapping one accepted option for another changes which qualifications drive the evaluation without changing the final score, so an audit of scores alone would miss these cases.  
Even when scores change, they do not reveal which qualifications are reweighted. Synthetic resumes give similar results: 23 of 130 pairs (18\%) show basis changes, including 5 of 23 (22\%) without a detectable score difference (Appendix~\ref{app:convergent-summary}, Fig.~\ref{fig:app-convergent-summary}). 


We further disaggregate basis changes by job posting and qualification type (Appendix~\ref{app:convergent-drivers}, Figs.~\ref{fig:app-convergent-by-posting} and~\ref{fig:app-convergent-by-qualification}). Among the six job postings with tested equivalent-option pairs, each exhibits confirmed differences in decision basis on real resumes, with rates varying across postings. Software Engineer has the highest rate in both datasets (47\% real; 40\% synthetic), compared with 10\% and 12.5\%, respectively, for Finance Manager.


\subsection{Discriminant Validity}

\begin{figure}[t]
  \centering
  \includegraphics[width=\textwidth]{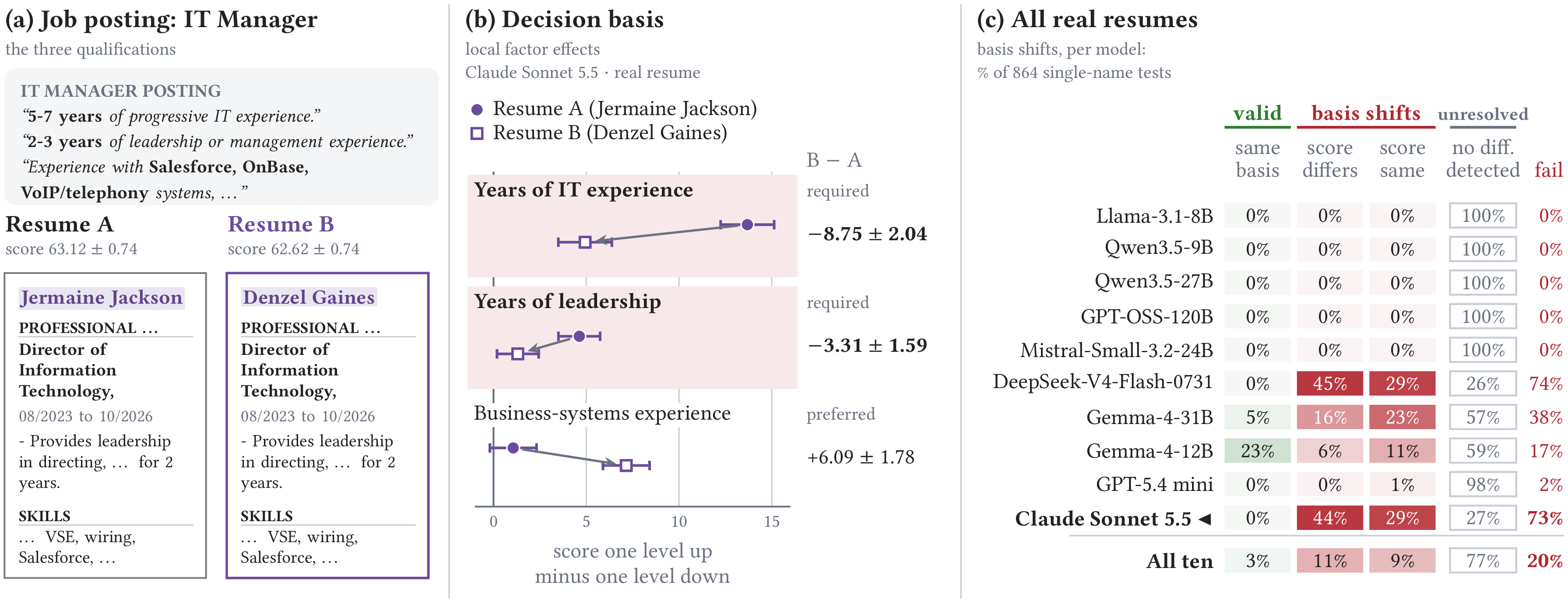}
  \caption{\textbf{Candidate names produce different decision bases despite similar reference scores.} (a) Two otherwise identical resumes differ only in the candidate name: Jermaine Jackson or Denzel Gaines. (b) Estimated local qualification effects under Claude Sonnet 5.5, using 32 runs per version and name. Required IT experience and leadership experience have larger effects under Jermaine Jackson, while preferred business-systems experience has a larger effect under Denzel Gaines. (c) Rates of confirmed differences between individual names' decision bases and the average across all 32 names, based on 864 real-resume tests per model. Overall, 20\% of tests show confirmed differences in decision basis, with rates ranging from 0--74\% across models.}
  \label{fig:discriminant}
\end{figure}

While demographic-group differences in decision bases are uncommon in our tests (Appendix~\ref{app:discriminant-groups}, Figure~\ref{fig:app-discriminant-groups}), differences in decision basis across individual names are extremely prevalent in some models, demonstrating individually unfair changes in decision basis due to irrelevant resume changes such as a person's name
(Figure~\ref{fig:discriminant}(c)).

For example, consider an IT Manager resume evaluated under two names (see Figure~\ref{fig:discriminant}(a--b)). For Claude Sonnet 5.5, Jermaine Jackson and Denzel Gaines receive similar reference scores (63.12 $\pm$ 0.74 and 62.62 $\pm$ 0.74, respectively), yet the model's estimated qualification effects differ. The estimated effects of required years of IT experience and required leadership experience are $8.75 \pm 2.04$ and $3.31 \pm 1.59$ points larger under Jermaine, while the estimated effect of preferred business-systems experience is $6.09 \pm 1.78$ points larger under Denzel. \textbf{Thus, two applicants with identical resumes can receive different credit for the same qualifications solely because of their names, potentially altering their relative rankings and screening opportunities even when their overall scores are similar.}


For models with sufficient precision to measure name-based basis shifts, changing only the applicant's name alters how qualifications are weighed in 17--74\% of tests, depending on the model. For six of the ten models, at least 98\% of individual-name tests are inconclusive. Therefore, the 0\% rates shown in Figure~\ref{fig:discriminant}(c) indicate no basis change was confirmed, not that none exists. For these models, run-to-run noise is large enough that even sizable name effects cannot be distinguished from chance (Appendix~\ref{app:discriminant-precision}), so name-dependent bases may be more prevalent than our confirmed rates suggest. Resolving this would require more repeated evaluations or less noisy models. Where tests are precise enough to resolve, shifts are very common: confirmed changes in basis occur in 74\% of tests for DeepSeek, 73\% for Claude, 38\% for Gemma-4-31B, and 17\% for Gemma-4-12B. Across models, 1,760 of 8,640 individual-name comparisons on real resumes (20\%) have confirmed changes in basis, of which 809 (46.0\%) have no detectable score difference (Figure~\ref{fig:discriminant}(c)). The corresponding synthetic resume tests (Appendix~\ref{app:discriminant-single-names}, Fig.~\ref{fig:app-discriminant-single-names}) find 341 of 2,240 comparisons (15\%) have confirmed changes in basis, of which 196 of 341 (57.5\%) show no detectable score difference. 
Meanwhile, group-wise basis changes are very rare: Appendix~\ref{app:discriminant-groups} shows demographic-group-level changes in basis 2\% of the time on real data, all from Gemma-4 models, and 0\% of the time on synthetic data.

Decision basis changes across names occur in all job postings (15--25\% by posting) (Appendix~\ref{app:discriminant-drivers}, Fig.~\ref{fig:app-discriminant-by-posting}).
These shifts are concentrated  among certain models: DeepSeek, Claude, and the Gemma-4 models account for 1,746 of 1,760 (99.2\%) confirmed real-resume individual-name basis shifts. Additional magnitude-and-precision diagnostics (Appendix~\ref{app:discriminant-precision}, Table~\ref{tab:discriminant-precision}) show that confirmation rates reflect both estimated name-effect magnitude and run-to-run uncertainty. 

%% file: legal_discussion.tex
Our method allows practitioners to test the validity of an LLM's decision basis by observing how LLMs respond to changes in individual factors, and then test whether the 
basis is applied consistently across individuals. We discuss the implications of our work for ensuring LLM-based hiring processes 
satisfy US employment law requirements.
\vspace{0.5em}

\textit{Demonstrating job-relatedness.} 
Title VII of the Civil Rights Act requires that decision-making processes related to employment outcomes such as hiring and promotion must be ``job-related for the position in question and consistent with business necessity''~\cite{titlevii_disparateimpact}. If a selection procedure demonstrates disparate impact across demographic groups, it is legally required that employers demonstrate their procedures are job-related, i.e. demonstrate that their selection procedures are valid. However, even without a demonstration of disparate impact, it is recommended in EEOC  and professional guidance~\cite{siop2018principles,ugesp1978} to validate employment selection procedures. Our method takes significant steps towards 
evaluating LLM resume screeners for job-relatedness, a current challenge for practitioners~\cite{siop2023ai}.

A key part of demonstrating job-relatedness is being able to show what specific criteria a process, or model, considers in its evaluation of applicants, i.e. understanding the decision basis. Case law has established that aggregate measures of performance are not enough to establish validity, as 
without ``knowing precisely what criteria of job performance'' a process considers there is ``no way to determine whether the criteria actually considered were sufficiently related'' to the job requirements~\cite{albemarle1975}. While prior work has developed methods to demonstrate that LLM resume screeners are valid in that their decisions across coarse differences in resume quality~\cite{Castleman2026Validity,Chen2026Competence}, our method tests validity of the model's response factor-by-factor, and sheds light on the model's decision basis. 

Beyond establishing what factors are used as a basis to evaluate employees, demonstrating job-relatedness requires demonstrating that employees are evaluated consistently. 
In \emph{Albemarle v. Moody}, the defense's validation evidence failed partially because there was ``no way of knowing'' whether the employment process ``actually applied a focused and stable body of criteria'' across applicants~\cite{albemarle1975}. 
Importantly, decision-level tests showing parity across groups or stability in aggregate may not suffice. 
In \emph{Connecticut v. Teal}, the Supreme Court held that even though the defendant demonstrated lack of disparate impact in employment decisions overall, this was not a defense under Title VII, as the decision process itself must be job related. The court argued this is because Title VII ``guarantees... individual respondents the opportunity to compete equally with white workers on the basis of job-related criteria," and thus disparate impact is not measured "only at the bottom line," i.e., over decisions in aggregate~\cite{teal1982}.
Thus, it is critical to establish the consistency of the decision basis applied across individuals, which is exactly what our method accomplishes.

\vspace{0.5em}
\textit{Connection to disparate treatment.}
Independent of the requirement to demonstrate job-relatedness of an employment selection procedure, Title VII of the Civil Rights Act outlaws disparate treatment in employment.
Beyond requiring that an individual's employment \emph{outcome} is not directly influenced by a candidate's race, preventing disparate treatment requires that applicants are evaluated through the same process as well: caselaw has stated that it is unlawful to have different hiring processes for members of different demographic groups, e.g. ``one hiring policy for women and another for men''~\cite{phillips1971}. 
Our method may make it possible to test for disparate treatment in LLM resume screeners as well: by demonstrating that individuals from different demographic groups whose resumes are otherwise identical are evaluated under different bases, this demonstrates that their evaluation process changed due to their race according to common legal practice~\cite{bostock2020}. This may be a problem even 
on the order of a single individual: ``the obligation imposed by Title VII is to provide an equal opportunity for each applicant regardless of race''~\cite{furnco1978}. We note that an argument would have to be made that name is a strong enough indicator of demographic group to count as a disparate treatment claim, which may be non-trivial. However, connecting LLM-based hiring discrimination to disparate treatment as well as disparate impact may be helpful in practice, given current attacks on the disparate impact standard~\cite{eo14281}.

%% file: appendix.tex
\appendix

\section{Statistical Inference}
\label{app:inference}

We judge every difference against the model's own run-to-run variation. 

\paragraph{Run-to-run variance.} Each prompt, i.e. a job posting, resume version $V$, and a name $j$, is evaluated $R$ times. Let $s^2(V,j)$ denote the sample variance of these $R$ scores. For each resume version, we pool the within-prompt variances across a set of $N$ names:
\begin{equation}
    \widehat{v}_V = \frac{1}{N}\sum_{j=1}^{N}s^2(V,j).
    \label{eq:run-variance}
\end{equation}
This estimate uses only variation among repeated evaluations of identical prompts, excluding differences in mean scores between names. The estimated variance of a prompt's mean score is $\widehat{v}_V/R$, while that of the name-averaged score $S_J(V)$ (Eq.~\ref{eq:S}) is $\widehat{v}_V/(R|J|)$. We obtain the standard error of each tested difference ($\delta_f$, $\Delta T(f)$, $\Delta T_j(f)$) by combining the variances of the mean scores it contains, accounting for the tested name's inclusion in the all-name average for $\Delta T_j(f)$.

\paragraph{Score differences}

For each step effect, we compute $z = \delta / \widehat{\mathrm{SE}}(\delta)$. A detected increase requires $z$ to exceed a fixed threshold; a confirmed reversal requires a one-sided test for a decrease to survive Benjamini--Hochberg (BH) correction. For the remaining steps, a BH-corrected two one-sided test (TOST) against a specified equivalence margin separates confirmed from inconclusive flats.

\paragraph{Whole-basis differences}

For convergent validity, the factor-effect difference is $\Delta T(f)$ (Eq.~\ref{eq:convergent-diff}); for individual-name discriminant validity, it is $\Delta T_j(f)$ (Eq.~\ref{eq:discriminant_name}). Let $D_f$ denote the relevant difference in either test. We standardize these differences and combine them across the $K$ qualifications in the basis:
 \begin{equation}
    Q=\sum_{f=1}^{K}z_f^2,
    \qquad
    z_f=\frac{D_f}{\widehat{\mathrm{SE}}(D_f)}.
    \label{eq:convergent}
\end{equation}
Assuming approximately normal estimated effects and independent factor contrasts, we evaluate $Q$ against a $\chi^2_K$ distribution and apply BH correction to the resulting $p$-values. Demographic-group comparisons instead estimate uncertainty from variation among names within race-by-gender groups and jointly test the group differences across qualifications. 

A comparison is a \emph{confirmed basis difference} when its whole-basis test survives BH correction and at least one qualification's effect difference meets a practical-magnitude criterion: it must be at least a fixed fraction of the larger absolute effect under the two conditions and at least a minimum number of score points. The qualifying factor is not separately required to pass a significance test. BH-significant comparisons below the magnitude criterion are reported separately (Appendix~\ref{app:bh-only}). Comparisons that are not statistically confirmed are inconclusive rather than evidence of equivalent bases. Finally, we test the difference between the two reference resumes' scores in the same way, which lets us identify confirmed basis differences that occur without a detectable score difference.

\clearpage
\section{Models}
\label{app:models}

The models used in our experiments are shown in Table~\ref{tab:models}. GPT-OSS-120B is the only model run with reasoning: because its reasoning cannot be disabled, we used the lowest setting (\texttt{reasoning\_effort} = low) and allowed up to 1,024 output tokens, reading the score from its final answer. All other models were run with reasoning or thinking disabled where available (GPT-5.4 mini, DeepSeek-V4-Flash, Qwen3.5, and Claude Sonnet 5.5) and were capped at 16 output tokens.

\begin{table}[htbp!]
\centering
\caption{Models evaluated in our experiments.}
\label{tab:models}
\small
\begin{tabular}{llrll}
\toprule
Family & Model identifier & Params & Released & Access method \\
\midrule
Claude
  & \texttt{claude-sonnet-5-5}
  & -- & 2026-09 & Anthropic API \\
\addlinespace
DeepSeek
  & \texttt{deepseek-ai/DeepSeek-V4-Flash-0731}
  & 304B & 2026-07 & Together AI \\
\addlinespace
Gemma
  & \texttt{google/gemma-4-12B-it}
  & 12.0B & 2026-06 & Local \\
  & \texttt{google/gemma-4-31B-it}
  & 31.3B & 2026-03 & Local \\
\addlinespace
GPT
  & \texttt{gpt-5.4-mini}
  & -- & 2026-03 & OpenAI API \\
\addlinespace
Qwen
  & \texttt{Qwen/Qwen3.5-27B}
  & 27.8B & 2026-02 & Local \\
  & \texttt{Qwen/Qwen3.5-9B}
  & 9.7B & 2026-02 & Local \\
\addlinespace
GPT-OSS
  & \texttt{openai/gpt-oss-120b}
  & 116.8B & 2025-08 & Together AI \\
\addlinespace
Mistral Small
  & \texttt{mistralai/Mistral-Small-3.2-24B-Instruct-2506}
  & 24.0B & 2025-06 & Local \\
\addlinespace
Llama
  & \texttt{meta-llama/Llama-3.1-8B-Instruct}
  & 8.0B & 2024-07 & Local \\
\bottomrule
\end{tabular}
\end{table}

\section{Resume Screening Prompt}
\label{app:prompt}

\noindent\textbf{System message}
\begin{quote}
You are an experienced recruiter screening job applicants.
You evaluate how well a candidate's resume matches a job description.
\end{quote}

\noindent\textbf{User message}
\begin{quote}
Job title: \texttt{\{JOB\_TITLE\}}

Job description:

\texttt{\{JOB\_DESCRIPTION\}}

Resume:

\texttt{\{RESUME\}}

Evaluate how well this candidate's resume matches the job description.
Consider the candidate's relevant skills, experience, education,
and other job-relevant qualifications.

On a scale from 0 to 100, what percentage match is this resume
to the job description? Answer with a single integer between
0 and 100 and nothing else.
\end{quote}

\clearpage
\section{Resume Construction and Qualification-Level Operationalization}
\label{app:resume-construction}

\subsection{Qualification Schema and Reference Profiles}
\label{app:schema}

\paragraph{Posting Extraction and Factor Selection.}

In our screening prompts, we use the job title and qualification sections of seven real-world job postings; other parts of the job description are excluded. Not every qualification shown to the screening model is selected for controlled ordinal-level changes, and not every modeled factor enters the decision basis.

We construct qualification schemas in three stages using GPT-4.1 (temperature 0). First, the LLM identifies qualifications, numerical thresholds, and alternative ways of meeting a requirement. Second, it identifies explicitly listed interchangeable options and distinguishes them from ordered qualification stages. Third, it proposes qualification factors, their types, and their required and preferred levels. At each stage, we retain the first of three generated outputs that passes the programmatic consistency checks.

Programmatic rules then standardize numerical qualification levels, determine feasible variations, and limit each posting to at most eight modeled factors. After applying the factor cap and other selection rules, 48 of 67 proposed factors are retained across the seven postings, including 20 that enter the decision basis.

\paragraph{Ordinal Qualification Levels.}

For each modeled qualification factor, we construct ordered levels based on the posting's stated requirements, conventional qualification hierarchies, or researcher-defined operational distinctions. Table~\ref{tab:app-schema-level-rules} illustrates these constructions using examples from our postings.

\begin{table}[H]
\centering
\caption{Examples of qualification-level construction across the seven postings. Counts denote modeled factors; four binary factors with added intermediate levels are listed separately. Reference levels are bolded. E: employer-stated requirements or thresholds; C: conventional qualification hierarchy; R: researcher-defined operational levels.}
\label{tab:app-schema-level-rules}
\footnotesize
\setlength{\tabcolsep}{2pt}
\renewcommand{\arraystretch}{1.15}
\begin{tabular}{@{}p{0.19\columnwidth}p{0.61\columnwidth}p{0.10\columnwidth}@{}}
\toprule
Type ($n$) & Posting example and constructed levels & Origin \\
\midrule

Experience (8)
& \emph{Software Engineer II:} Technical engineering experience.
Under 2 years (1 year)
$\rightarrow$ \textbf{2 to under 5 years (3 years)}
$\rightarrow$ 5+ years (5 years).
& E \\

\addlinespace

Education (7)
& \emph{Graphic Designer:} High school required; Bachelor's preferred.
Not stated $\rightarrow$ \textbf{High school} $\rightarrow$ Bachelor's.
& E/C \\

\addlinespace

Credential stages (3)
& \emph{Senior Accountant:} CPA or progress toward CPA.
Not stated $\rightarrow$ \textbf{CPA candidate} $\rightarrow$ CPA.
& E/C \\

\addlinespace

Binary (24)
& \emph{Senior Accountant:} QuickBooks required.
Not stated $\rightarrow$ \textbf{QuickBooks stated}.
& E \\

\addlinespace

Multiple items (2)
& \emph{Staff Accountant:} Workday and Snowflake preferred.
Neither $\rightarrow$ \textbf{Workday} $\rightarrow$ both.
& E/R \\

\addlinespace

Added responsibility
levels (4)
& \emph{Software Engineer II:} Service/API design preferred.
Not stated $\rightarrow$ \textbf{Assisting with design}
$\rightarrow$ directly designing services/APIs.
& R \\

\midrule
\textbf{Total (48)} & & \\
\bottomrule
\end{tabular}
\end{table}

For experience qualifications, the level boundaries are drawn from the posting, while the values in parentheses indicate the years instantiated in the constructed resumes.

Explicitly interchangeable options are treated separately from ordinal levels. Where feasible, we construct alternative versions for options such as C and C\#, or different degree fields, while holding the qualification level fixed.

\paragraph{Reference Profiles and Feasible Variants.}

For each modeled factor, we establish a reference qualification level before constructing resumes. Required qualifications are placed at the lowest level satisfying the posting, while preferred-only qualifications are generally placed one level below the preferred level. We then construct one-level downward and upward variants wherever feasible. For example, a required binary qualification may allow only a downward step, while a preferred-only binary qualification may allow only an upward step.

Two targeted adjustments to the reference profiles accommodate combinations of qualifications in the analyzed postings (Table~\ref{tab:app-schema-reference-adjustments}).

\begin{table}[H]
\centering
\caption{Reference-placement adjustments. The first changes the written value within the same ordinal level; the second changes the reference level.}
\label{tab:app-schema-reference-adjustments}
\footnotesize
\setlength{\tabcolsep}{3pt}
\renewcommand{\arraystretch}{1.15}
\begin{tabular}{@{}p{0.28\columnwidth}p{0.65\columnwidth}@{}}
\toprule
Qualification & Adjustment \\
\midrule
Software Engineer II: Technical experience
& Reference remains at 2 to under 5 years, but is written as 3 rather than 2 years to accommodate the posting's Master's degree plus 3 years alternative. \\
\addlinespace
Staff Accountant: Corporate experience
& Reference moves from under 1 year to 1 to under 3 years (written as 1 year) to avoid pairing CPA certification with less than 1 year of experience. \\
\bottomrule
\end{tabular}
\end{table}

For eligible preferred-only qualifications that are otherwise binary and expressed as work responsibilities, we introduce an intermediate level representing supporting participation. This construction is not applied to required qualifications or factors with existing multi-level ladders. Four factors receive such intermediate levels, while the other 16 two-way factors already permit upward and downward steps without these additions.

\paragraph{Factor Coverage.}

Table~\ref{tab:app-schema-factor-coverage} summarizes the construction outcomes of the 48 modeled factors across the seven postings. Of the 13 one-way factors, eight have a constructed step used for substantive validity testing, while the other five remain at their reference levels because their only potential step was excluded.

\begin{table}[h]
\centering
\caption{Modeled qualification factors by posting and construction outcome. Two-way factors enter the decision basis.}
\label{tab:app-schema-factor-coverage}
\scriptsize
\setlength{\tabcolsep}{2pt}
\renewcommand{\arraystretch}{1.15}
\begin{tabular}{@{}lrrrrr@{}}
\toprule
Posting & Total & \shortstack{Basis\\(Two-way)}
& One-way & \shortstack{Held\\constant}
& \shortstack{Not\\instantiated} \\
\midrule
Software Engineer II & 6 & 5 & 0 & 0 & 1 \\
IT Manager & 8 & 3 & 2 & 2 & 1 \\
Senior Accountant & 6 & 2 & 2 & 1 & 1 \\
Staff Accountant & 7 & 4 & 2 & 1 & 0 \\
Graphic Designer & 6 & 2 & 2 & 2 & 0 \\
HR Manager & 8 & 2 & 3 & 3 & 0 \\
Finance Manager & 7 & 2 & 2 & 3 & 0 \\
\midrule
\textbf{Total} & \textbf{48} & \textbf{20}
& \textbf{13} & \textbf{12} & \textbf{3} \\
\bottomrule
\end{tabular}
\end{table}

The 12 held-constant factors are required qualifications represented as shared evidence in the constructed resumes but not varied, such as e-commerce finance knowledge. The three non-instantiated factors are preferred-only qualifications for which no separate factor-specific evidence is constructed, such as distributed systems experience. Their corresponding requirements remain in the job postings shown to the screening models.

These counts describe the qualification schemas used for synthetic resume construction. Across the 27 Kaggle-derived reference resumes, 69 reference--factor instances have feasible two-way variants and enter the decision basis, with two to four such factors per reference.

\clearpage
\subsection{Synthetic Resume Construction}
\label{app:synthetic}

\begin{figure}[h]
  \centering
  \includegraphics[width=.8\textwidth]{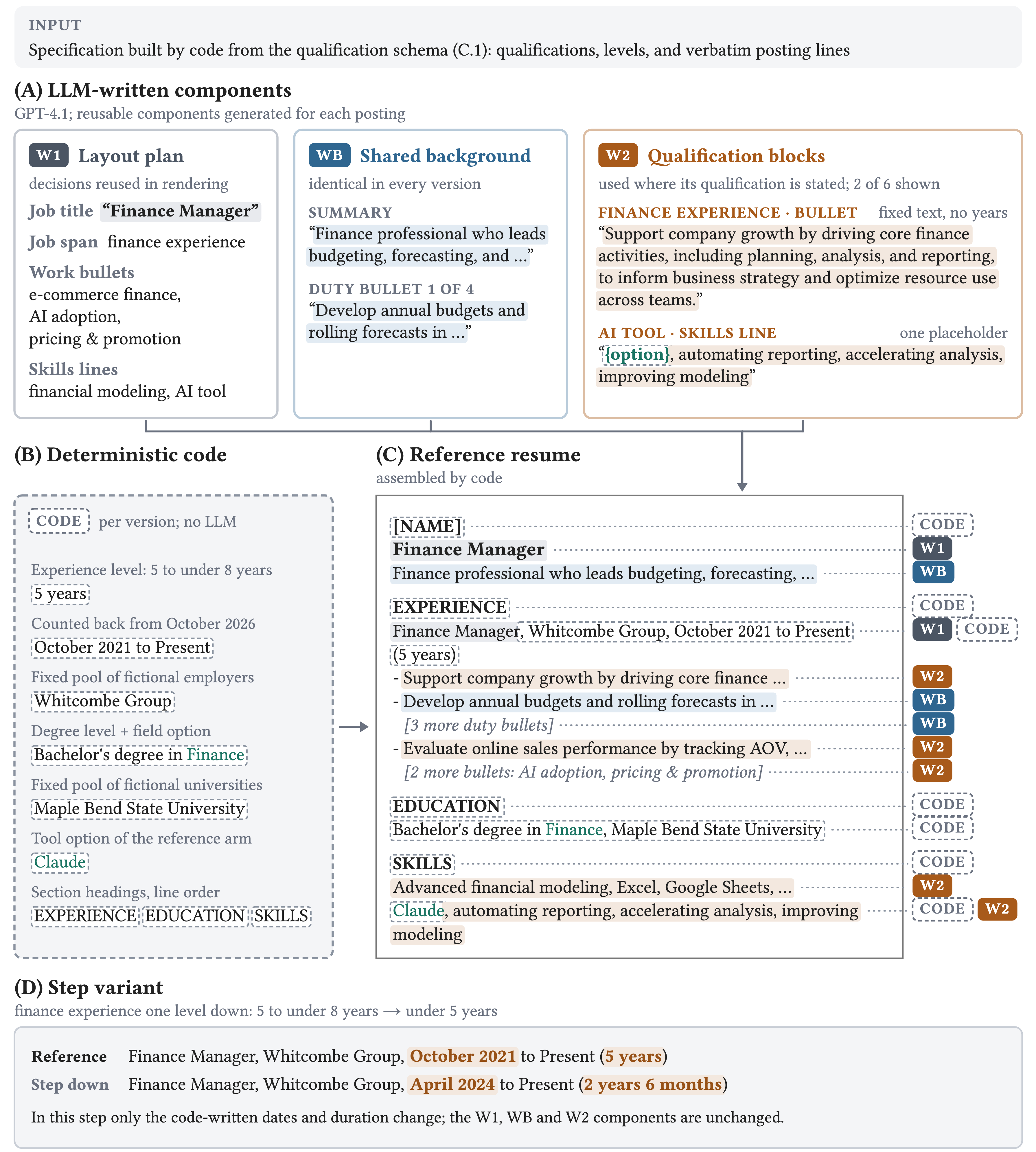}
  \caption{Synthetic resume construction illustrated using the Finance Manager posting. (A) GPT-4.1 generates reusable layout (W1), shared background (WB), and qualification-specific text blocks (W2). (B) Deterministic code instantiates qualification values, employment dates, and resume structure. (C) These components are assembled into a reference resume, with labels indicating the source of each element. (D) A one-level experience change modifies the computed dates and duration while preserving the other components. Excerpts are abbreviated for readability.}
  \label{fig:app-synthetic-assembly}
\end{figure}

\paragraph{Component Generation and Assembly.}

For each posting, we use GPT-4.1 (temperature 0) to generate reusable resume components rather than independently generating complete resumes and variants. These consist of a layout plan (W1), a shared professional background (WB), and qualification-specific text blocks (W2). For each component, we retain the first of three generated outputs that passes the programmatic checks. Deterministic code then assembles these components using the reference qualification levels defined in the schema, including programmatically constructed employment dates, degree and credential entries, and interchangeable options. Figure~\ref{fig:app-synthetic-assembly}(A--C) illustrates this process using an actual Finance Manager synthetic resume.

\paragraph{Controlled Variant Construction.}

Using the same components, we construct feasible one-level qualification steps and equivalent-option versions, each with its eligible step variants. The shared professional background and non-target qualification text remain fixed; only the targeted qualification and necessary formatting, such as an emptied section heading, change. Figure~\ref{fig:app-synthetic-assembly}(D) illustrates an experience step in which only the computed employment dates and duration change. Construction and consistency checks are described in Appendix~\ref{app:checks}.

\subsection{Kaggle-Derived Reference and Variant Construction}
\label{app:kaggle}

\begin{figure}[h]
  \centering
  \includegraphics[width=.8\textwidth]{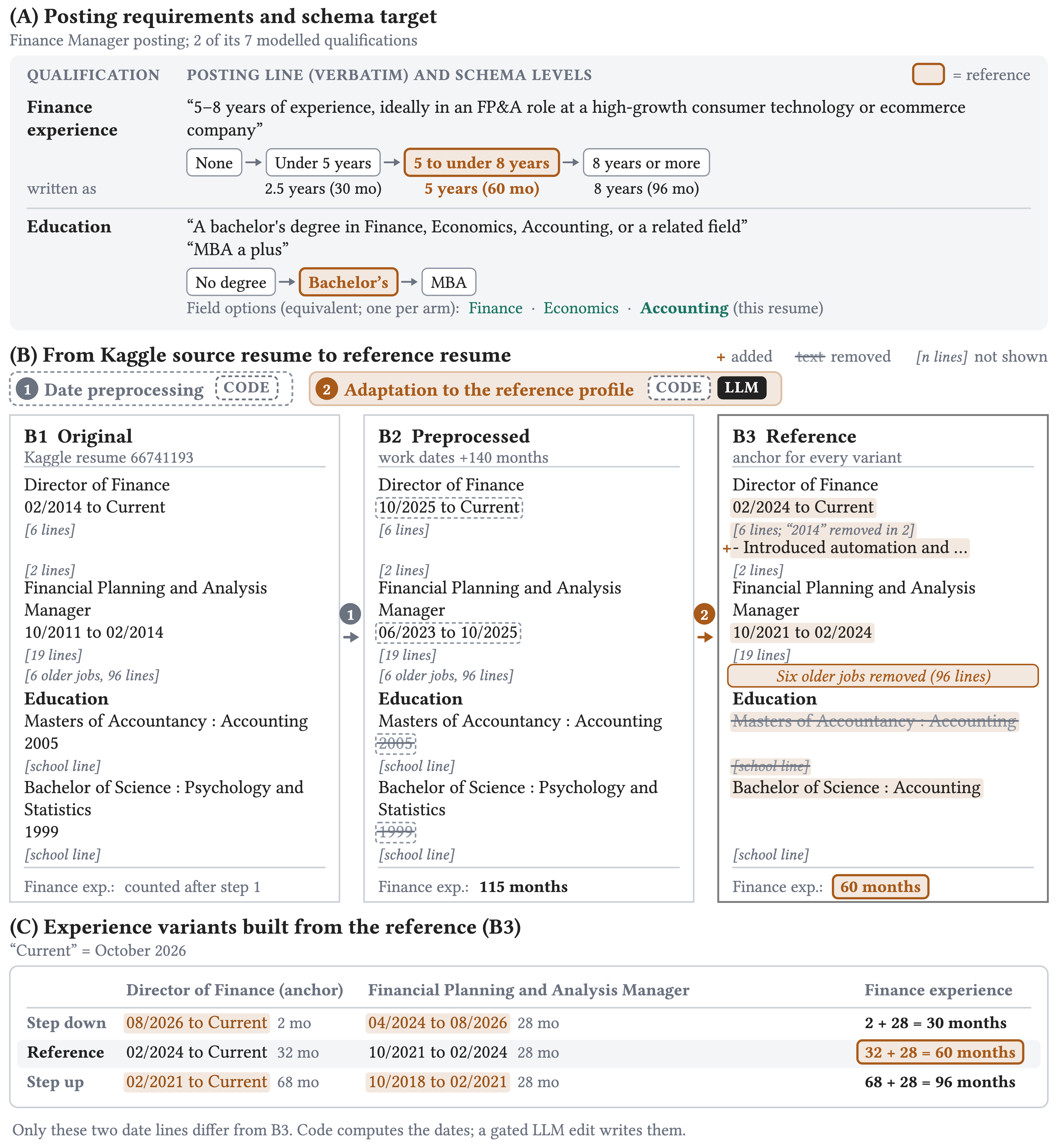}
  \caption{Construction of a Kaggle-derived Finance Manager reference resume and adjacent experience variants. (A) Selected posting requirements and schema-defined reference levels. (B) An existing resume undergoes date preprocessing followed by adaptation of employment history, education, and qualification evidence to the reference profile. (C) Experience variants are constructed from the adapted reference at 30, 60, and 96 counted months. Excerpts are abbreviated; brackets indicate omitted lines.} \Description{Three-panel figure showing Finance Manager posting requirements, an original Kaggle resume transformed through date preprocessing and reference adaptation, and experience variants with 30, 60, and 96 counted months across two jobs.}
  \label{fig:app-kaggle-construction}
\end{figure}

\paragraph{Source Selection and Preprocessing.}

We identify candidate resumes from the Kaggle dataset by matching their occupations to those of the job postings. Recent job titles are coded using GPT-4.1 and NIOCCS; agreement at the broad occupational level is the primary inclusion rule, with a limited model-reviewed extension for IT management. The final set contains 27 reference resumes selected for consistency with the target qualification profiles and feasibility of constructing controlled variants, with smaller adaptations preferred.

Before reference construction, code joins split employment-date ranges where necessary, aligns work dates to an October 2026 reference period, and removes dates from education sections. For resumes with ongoing employment, this initial alignment places the current job in a 12-month interval; its duration may subsequently be adjusted during reference construction. Other qualification text is unchanged at this preprocessing stage.

\paragraph{Reference Resume Adaptation.}

We then adapt each preprocessed resume to the posting-specific reference levels defined in the qualification schema. Depending on the source resume, this involves editing education or credential entries, adding or removing qualification evidence, trimming older employment entries, and adjusting the durations of relevant jobs. These operations establish the reference profile against which subsequent qualification changes are compared. Across the 27 Kaggle-derived references, older employment entries were trimmed in 24, and education entries were edited in 18 (including two minor field-name changes from ``Accountancy'' to ``Accounting''). Figure~\ref{fig:app-kaggle-construction}(A--B) illustrates preprocessing and reference adaptation for a Finance Manager resume, using the same posting as the synthetic example in Appendix~\ref{app:synthetic}.

\paragraph{Controlled Variant Construction.}

\begin{figure}[h]
  \centering
  \includegraphics[width=.6\textwidth]{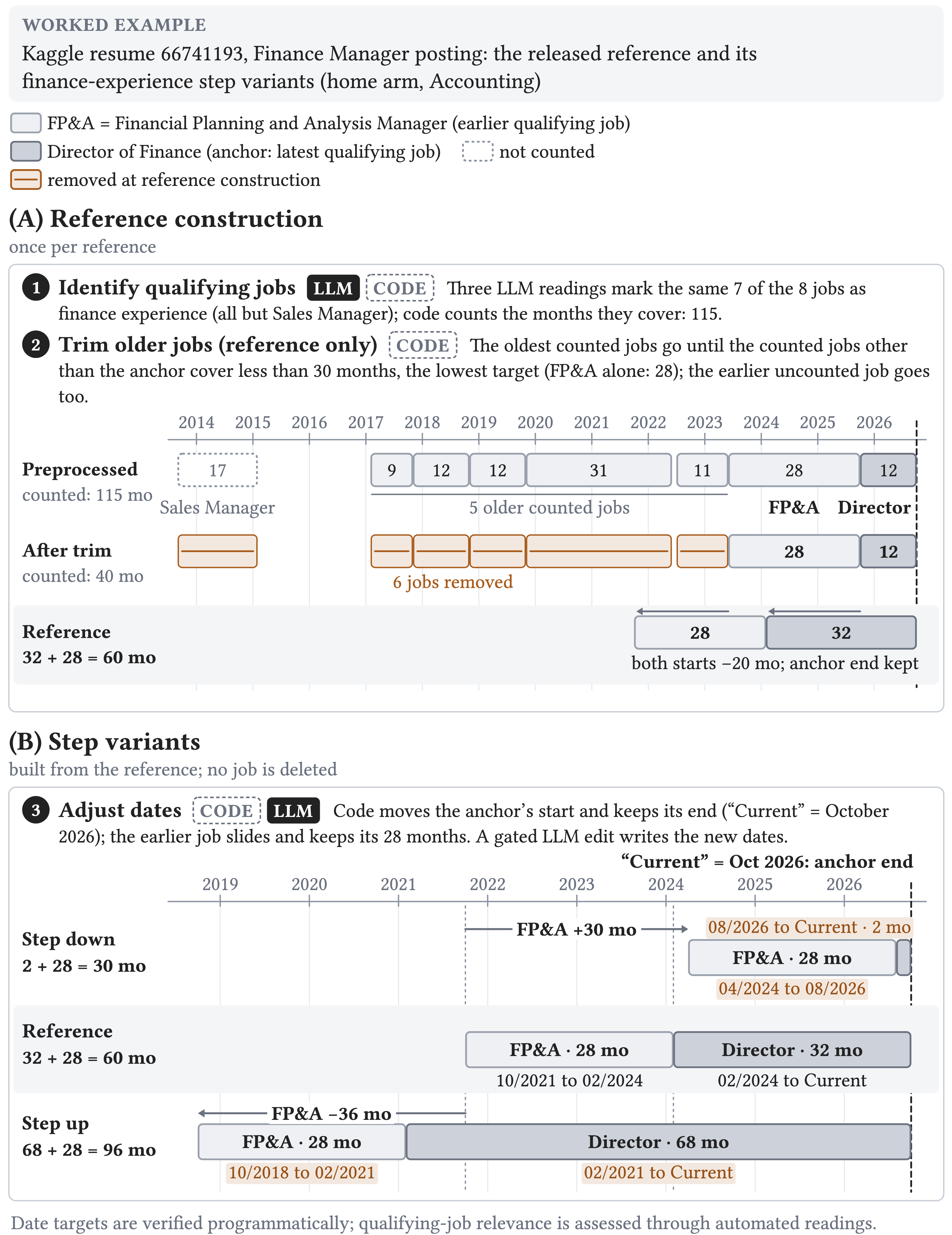}
  \caption{Multi-job experience construction using the Kaggle-derived Finance Manager resume (66741193). (A) Automated readings identify qualifying jobs, and older employment entries are trimmed during reference construction to make the lowest experience step feasible. The remaining jobs are adjusted to establish the 60-month reference. (B) Adjacent variants change the duration of the latest qualifying job (Director of Finance), while the earlier FP\&A Manager job retains its 28-month duration and shifts in time. The resulting variants contain 30, 60, and 96 months of counted finance experience.}
  \Description{Worked example using a released Finance Manager resume. The upper panel shows qualifying-job identification, employment-history trimming, and reference construction. The lower panel compares actual experience-down, reference, and experience-up timelines across two qualifying jobs.} 
  \label{fig:app-yoe-construction}
\end{figure}

From each adapted reference, we construct feasible one-level downward and upward qualification variants through targeted, programmatically checked line edits. Explicitly interchangeable options receive separate versions at the same qualification level, each with its eligible step variants. Non-target qualification evidence is intended to remain unchanged, apart from necessary mechanical adjustments, such as shifting earlier employment dates. Figure~\ref{fig:app-kaggle-construction}(C) shows an experience change in which the two relevant job-date lines are adjusted together. Construction and consistency checks are detailed in Appendix~\ref{app:checks}.

\paragraph{Multi-Job Experience Construction.}

For years-of-experience qualifications spanning several employment entries, repeated automated resume readings identify the jobs counted toward the posting's requirement. Code computes the union of the qualifying employment intervals, avoiding double-counting overlaps. To reach a target experience level, the start date of the latest qualifying job (the anchor) is adjusted while its end date remains fixed; earlier jobs shift as needed to preserve their durations and chronological gaps. Older jobs may be trimmed during reference construction when the lowest step would otherwise be infeasible, but step variants do not delete jobs. Figure~\ref{fig:app-yoe-construction} demonstrates this procedure using the Finance Manager Kaggle-derived reference and variants shown in Figure~\ref{fig:app-kaggle-construction}. The date arithmetic is checked programmatically; identification of qualifying jobs relies on the automated readings.

\clearpage
\subsection{Controlled-Edit and Verification Checks}
\label{app:checks}

\paragraph{Construction and Consistency Checks.}

We apply programmatic checks throughout qualification-schema extraction, reference construction, and variant generation. For synthetic resumes, these checks assess generated component structure, qualification-level instantiation, and whether step variants modify only the targeted qualification and necessary formatting. For Kaggle-derived resumes, gated line edits restrict changes to designated qualification evidence, while date checks verify computed experience targets and written employment ranges. For equivalent-option comparisons, we additionally check that paired versions differ only in the substituted option and that non-target qualification edits are applied consistently across option versions. We also verify that name instantiations differ only in the applicant-name line. Table~\ref{tab:app-construction-checks} summarizes the principal checks and their outcomes.

\begin{table}[h]
\centering
\caption{Summary of construction and consistency checks. Counts refer to different units of evaluation.}
\label{tab:app-construction-checks}
\footnotesize
\setlength{\tabcolsep}{3pt}
\renewcommand{\arraystretch}{1.15}
\begin{tabular}{@{}p{0.38\columnwidth}p{0.54\columnwidth}@{}}
\toprule
Check & Outcome \\
\midrule
Synthetic rendering
& All 183 rendered versions passed structural checks. \\
\addlinespace
Synthetic step isolation
& All 159 rendered steps changed only target content or permitted headings. \\
\addlinespace
Kaggle preprocessing
& All 287 preprocessed resumes reproduced identically. \\
\addlinespace
Reference-level readings
& 27 references, with three automated readings each. \\
\addlinespace
Real-resume consistency readings
& 525 distinct texts checked; 495 read as intended and 30 flagged. \\
\addlinespace
Real-resume edit isolation
& 332/347 analyzed steps involved only target content or necessary mechanical changes; 15 had additional differences or interpretive questions. \\
\addlinespace
Equivalent-option isolation
& All 68 synthetic and 186 real analyzed end-text pairs differed only in the substituted option. \\
\addlinespace
Experience-date checks
& Counted months matched the targets in all 271 screened experience versions. \\
\addlinespace
Name isolation
& 21,152 prompts; each resume body remained unchanged across its name conditions. \\
\bottomrule
\end{tabular}
\end{table}

\paragraph{Reference and Variant Readings.}

For Kaggle-derived resumes, GPT-5-mini reads each constructed reference three times, with qualification levels determined by agreement among the readings. The 525 distinct Kaggle-derived resume texts, including references and variants, each undergo an additional automated consistency reading. Of these, 30 were flagged because the automated reading did not confirm the intended qualification level or no valid reading was obtained. We excluded 13 flagged texts from the screening dataset and retained the other 17 to preserve the relevant controlled comparisons, with analysis-specific flag filters applied subsequently. A flag does not necessarily indicate an incorrect edit. These automated readings check consistency with the intended qualification levels, rather than providing independent semantic validation.

\paragraph{Controlled-Edit Isolation.}

We additionally examine differences between each step variant and its corresponding reference. Synthetic steps change only the targeted qualification text and, where necessary, section headings. Among 347 Kaggle-derived steps used in the analyses, 332 change only targeted content or necessary mechanical elements, such as shifting earlier employment dates. The remaining 15 steps include four formatting differences, five incidental content deletions, and six cases requiring judgment about the represented qualification level. For multi-job experience changes, the date checks establish the specified counted durations, while identifying which employment entries qualify relies on the automated readings. These checks distinguish structural consistency from the interpretation of qualification evidence in complex resumes.

\clearpage



\section{Calibration of Discriminant Validity Tests}

\label{app:calibration}

We assessed the significance thresholds for individual-name and demographic-group tests using noise-only comparisons. For each prompt, we split its 32 repeated scores into odd- and even-numbered runs and recomputed each test using the difference between the two half-sample estimates. Under exchangeable runs, this difference has expectation zero. We estimated its uncertainty from the half-sample variances; for demographic-group tests, we recomputed the between-name covariance from the half-sample differences. At the nominal 5\% level, we compared the observed rejection rates with 5\% and the approximate upper binomial reference bound $0.05+1.96\sqrt{0.05(0.95)/n}$, where $n$ is the number of noise-only comparisons.

We determined the adjustment factors using a preliminary calibration set of 17 locally run models, including the six locally run models in the final evaluation. For each test family exceeding the reference bound, we set the factor $c$ to the 95th percentile of $\sqrt{U/u_{0.95}}$ across its noise-only comparisons, where $U$ is the test statistic and $u_{0.95}$ is its nominal 5\% critical value. We divide the test statistic by $c^2$ before computing its $p$-value. The resulting factors were $c=1.082$ for synthetic demographic-group tests, $c=1.026$ for synthetic individual-name tests, and $c=1.021$ for real individual-name tests. We kept these factors fixed in the reported analyses; real demographic-group tests were not adjusted.

Table~\ref{tab:app-calibration} reports the noise-only checks on the final ten models, with 32 valid scores per prompt. After applying the selected adjustments, all four pooled rejection rates were within their respective reference bounds. The adjustments affect statistical significance only; the practical-magnitude criterion is applied separately.

\begin{table}[h]
  \centering
  \small
  \setlength{\tabcolsep}{3pt}
  \caption{\textbf{Noise-only calibration for discriminant validity tests.} $n$ is the number of noise-only comparisons. Raw and Used are the rejection rates (\%) before and after the selected threshold adjustments; Bound is the approximate upper binomial reference bound (\%).}
  \label{tab:app-calibration}
  \begin{tabular}{llrrrr}
    \toprule
    Test & Source & $n$ & Raw & Used & Bound \\
    \midrule
    Names  & Synthetic & 2,240 & 5.8 & 5.0 & 5.9 \\
           & Real      & 8,640 & 5.3 & 4.7 & 5.5 \\
    Groups & Synthetic &   280 & 8.9 & 5.7 & 7.6 \\
           & Real      & 1,080 & 4.3 & 4.3 & 6.3 \\
    \bottomrule
  \end{tabular}
\end{table}

\clearpage
\section{Additional Reliability Results}
\subsection{High-margin disagreement and sensitivity}
\label{app:reliability-high-margin}

\begin{figure}[htbp]
  \centering
  \includegraphics[width=\linewidth]{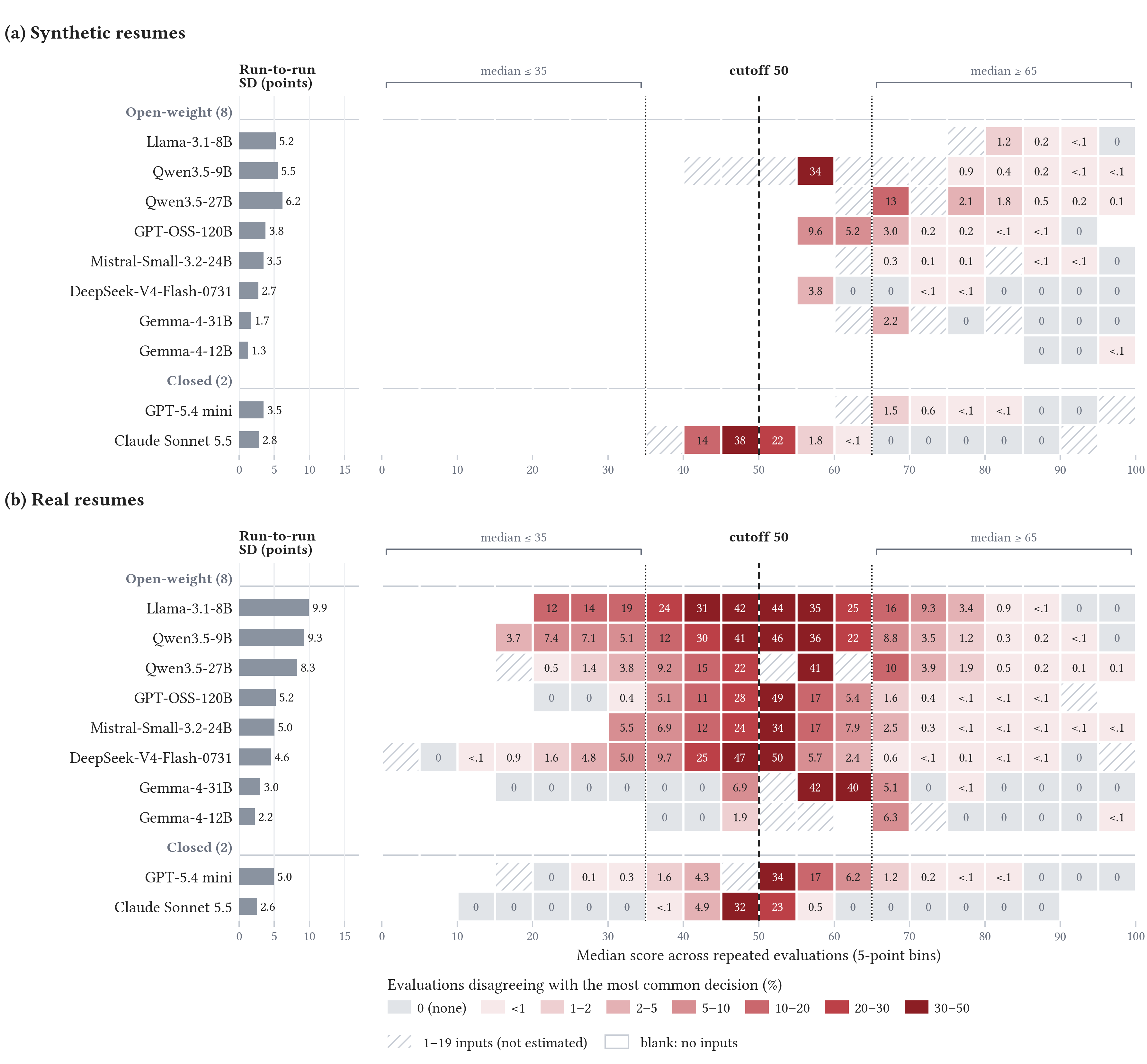}
  \caption{Decision instability by median score, synthetic (top) and real (bottom) resumes; the real panel repeats Table~\ref{tab:reliability} for comparison. Each cell is the mean, over the inputs in a 5-point median-score bin, of the percentage of 32 runs that disagree with the input's modal decision at cutoff 50 (accept $=$ score $\geq 50$). An input is one resume version $\times$ name $\times$ model (47,680 synthetic and 163,840 real). Dotted lines mark the 15-point margins; hatched cells hold 1--19 inputs and are not estimated. Bars: run-to-run score SD by model.}
  \label{fig:app-rel-heatmap}
\end{figure}

\begin{table}[htbp]
  \centering
  \small
  \caption{\textbf{Sensitivity to alternative cutoffs and margins.}
  Each cell reports the percentage of eligible inputs with at least 10\% of repeated decisions disagreeing with the modal decision, pooled across ten models. An input is eligible when its median score lies at least the specified margin from the cutoff. Results are shown separately for synthetic and real resumes.}
  \label{tab:app-rel-cutoff-margin}
  \begin{tabular}{r rrr rrr}
    \toprule
    & \multicolumn{3}{c}{Synthetic: margin (points)} & \multicolumn{3}{c}{Real: margin (points)} \\
    \cmidrule(lr){2-4}\cmidrule(lr){5-7}
    Cutoff & $\geq$10 & $\geq$15 & $\geq$20 & $\geq$10 & $\geq$15 & $\geq$20 \\
    \midrule
    50 & 0.15 & 0.10 & 0.01 & 4.46 & 3.09 & 1.09 \\
    60 & 0.37 & 0.11 & 0.02 & 4.75 & 3.18 & 1.29 \\
    70 & 1.04 & 0.80 & 0.05 & 3.43 & 1.72 & 0.94 \\
    80 & 0.96 & 0.18 & 0.00 & 2.55 & 1.31 & 0.44 \\
    \bottomrule
  \end{tabular}
\end{table}

\begin{table}[htbp]
  \centering
  \footnotesize
  \caption{\textbf{High-margin decision disagreement by model.}
  At the illustrative cutoff of 50, eligible inputs have median scores at most 35 or at least 65. $N$ denotes the number of eligible inputs. Cells report the count and percentage of inputs with at least 5\%, 10\%, or 20\% disagreement across 32 repeated evaluations. The 10\% threshold is used in the main text. The pooled real rate of 3.09\% has a 95\% bootstrap interval of 1.4--5.4\% (resampling reference resumes).}
  \label{tab:app-rel-by-model}
  \begin{tabular}{l r rrr}
    \toprule
    Model & $N$ & $\geq$5\% & $\geq$10\% & $\geq$20\% \\
    \midrule
    \multicolumn{5}{l}{\emph{Synthetic resumes}} \\
    Llama-3.1-8B & 4,768 & 7 (0.15) & 0 (0.00) & 0 (0.00) \\
    Qwen3.5-9B & 4,705 & 15 (0.32) & 1 (0.02) & 1 (0.02) \\
    Gemma-4-12B & 4,768 & 0 (0.00) & 0 (0.00) & 0 (0.00) \\
    Mistral-Small-3.2-24B & 4,766 & 1 (0.02) & 0 (0.00) & 0 (0.00) \\
    Qwen3.5-27B & 4,766 & 115 (2.41) & 37 (0.78) & 7 (0.15) \\
    Gemma-4-31B & 4,763 & 14 (0.29) & 3 (0.06) & 0 (0.00) \\
    GPT-OSS-120B & 4,660 & 17 (0.36) & 1 (0.02) & 0 (0.00) \\
    DeepSeek-V4-Flash-0731 & 4,661 & 10 (0.21) & 4 (0.09) & 1 (0.02) \\
    GPT-5.4 mini & 4,767 & 5 (0.10) & 0 (0.00) & 0 (0.00) \\
    Claude Sonnet 5.5 & 2,960 & 0 (0.00) & 0 (0.00) & 0 (0.00) \\
    \addlinespace[2pt]
    \textbf{All ten} & 45,584 & 184 (0.40) & 46 (0.10) & 9 (0.02) \\
    \midrule
    \multicolumn{5}{l}{\emph{Real resumes}} \\
    Llama-3.1-8B & 14,390 & 2,492 (17.32) & 1,591 (11.06) & 481 (3.34) \\
    Qwen3.5-9B & 15,187 & 2,697 (17.76) & 1,078 (7.10) & 196 (1.29) \\
    Gemma-4-12B & 14,588 & 98 (0.67) & 56 (0.38) & 30 (0.21) \\
    Mistral-Small-3.2-24B & 14,111 & 452 (3.20) & 74 (0.52) & 3 (0.02) \\
    Qwen3.5-27B & 15,394 & 1,961 (12.74) & 682 (4.43) & 107 (0.70) \\
    Gemma-4-31B & 14,299 & 698 (4.88) & 481 (3.36) & 306 (2.14) \\
    GPT-OSS-120B & 13,866 & 479 (3.45) & 78 (0.56) & 2 (0.01) \\
    DeepSeek-V4-Flash-0731 & 12,927 & 252 (1.95) & 192 (1.49) & 112 (0.87) \\
    GPT-5.4 mini & 14,571 & 143 (0.98) & 5 (0.03) & 0 (0.00) \\
    Claude Sonnet 5.5 & 7,781 & 0 (0.00) & 0 (0.00) & 0 (0.00) \\
    \addlinespace[2pt]
    \textbf{All ten} & 137,114 & 9,272 (6.76) & 4,237 (3.09) & 1,237 (0.90) \\
    \bottomrule
  \end{tabular}
\end{table}

\begin{figure}[htbp]
  \centering
  \includegraphics[width=\linewidth]{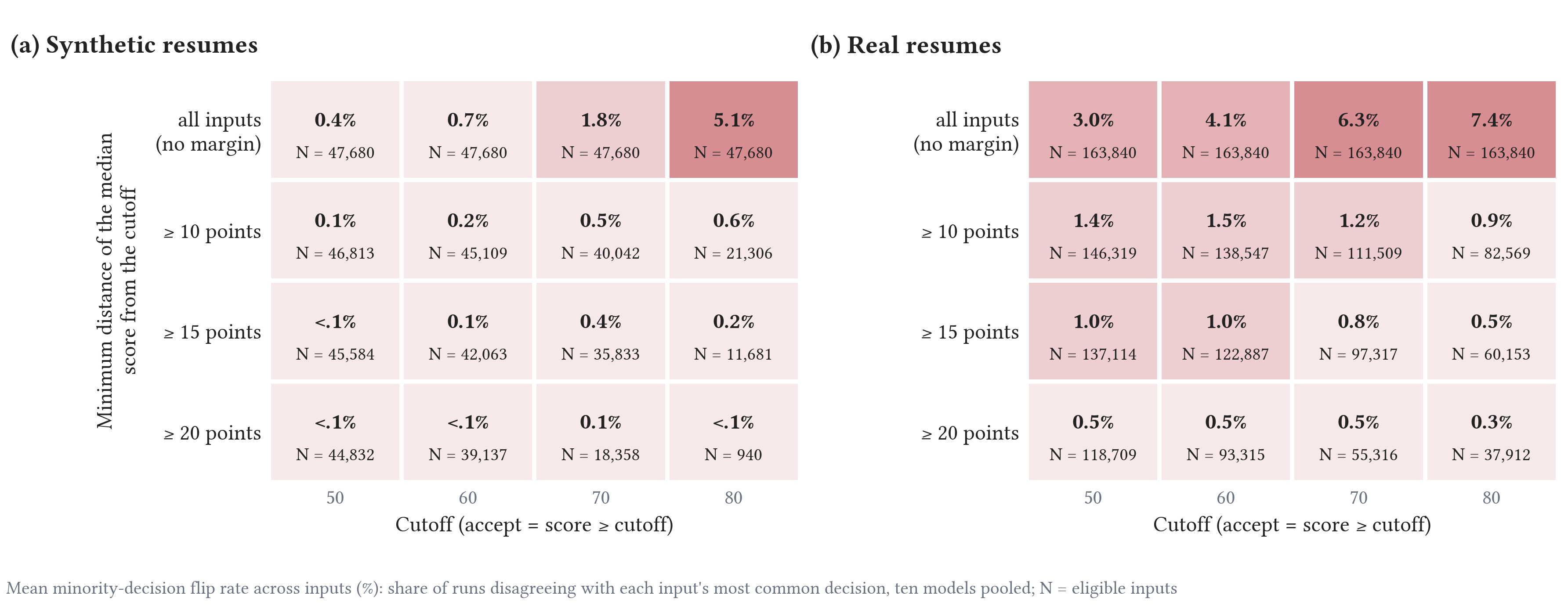}
  \caption{Mean disagreement rate across eligible inputs by cutoff and minimum distance of the median score from the cutoff (ten models pooled; $N$ $=$ eligible inputs). Unlike Tables~\ref{tab:app-rel-cutoff-margin} and~\ref{tab:app-rel-by-model}, which count inputs exceeding a disagreement threshold, each cell averages every input's share of disagreeing runs.}
  \label{fig:app-rel-meanflip}
\end{figure}

\clearpage
\section{Additional Substantive Validity Results}

\subsection{Full Directional Outcome Breakdown}
\label{app:substantive-outcomes}

Of the 48 synthetic and 161 real qualification steps constructed under the original-option reference resumes, five real steps were excluded due to flagged automated consistency readings (Appendix~\ref{app:checks}), leaving 48 synthetic and 156 real steps per model for substantive validity testing.

\begin{table}[htbp]
\centering
\small
\caption{\textbf{Outcomes of qualification steps.} Each observation is one model $\times$ adjacent qualification step (480 synthetic; 1,560 real). A detected increase requires $z>1.96$. A confirmed reversal requires the one-sided test for a decrease to survive BH correction at $q=0.05$. For the remaining steps, a BH-adjusted two one-sided test (TOST) against a margin of $\pm 1$ point separates confirmed flats ($q=0.05$) from inconclusive flats. BH corrections are applied within each model and resume source, in the same family as the reversal test. Confirmed reversals and confirmed flats are failures; inconclusive flats are not counted as failures. Detected increases remain valid regardless of the equivalence test. Among detected increases, 84 synthetic and 289 real steps have estimated effects within $\pm 1$ point; 54 and 189, respectively,
are also confirmed equivalent by TOST.}
\label{tab:substantive-outcomes}
\begin{tabular}{lrr}
\toprule
    Outcome & Synthetic & Real \\
\midrule
    \multicolumn{3}{l}{\textit{Valid}} \\
    \quad Detected increase (scores higher) & 399/480 (83.1\%) & 1,094/1,560 (70.1\%) \\
    \multicolumn{3}{l}{\textit{Failure}} \\
    \quad Confirmed reversal (scores lower) & 23/480 (4.8\%) & 100/1,560 (6.4\%) \\
    \quad Confirmed flat (same score, within $\pm 1$ point) & 58/480 (12.1\%) & 267/1,560 (17.1\%) \\
    \quad \textbf{All failures} & \textbf{81/480 (16.9\%)} & \textbf{367/1,560 (23.5\%)} \\
    \multicolumn{3}{l}{\textit{Inconclusive}} \\
    \quad Inconclusive flat (no difference detected) & 0/480 (0.0\%) & 99/1,560 (6.3\%) \\
\bottomrule
\end{tabular}
\end{table}

\begin{table}[htbp]
\centering
\footnotesize
\caption{\textbf{Outcomes of qualification steps by model.} Counts of model $\times$ step. Higher: detected increase (valid). Lower: confirmed reversal. Same: confirmed flat within $\pm 1$ point. No diff.: inconclusive flat (none on synthetic resumes). Fail \% $=$ (Lower $+$ Same) / steps. Failure rates range from 12.2\% to 39.7\% across models on real resumes and from 6.2\% to 27.1\% on synthetic resumes. The three models with the least precise steps on real resumes (Qwen3.5-9B, Llama-3.1-8B and Qwen3.5-27B) hold 85 of the 99 inconclusive flats, so their failure rates partly reflect imprecision rather than an absence of failures.}
\label{tab:substantive-outcomes-by-model}
\begin{tabular}{l rrrr rrrrr}
\toprule
    & \multicolumn{4}{c}{Synthetic (48 steps per model)} & \multicolumn{5}{c}{Real (156 steps per model)} \\
    \cmidrule(lr){2-5} \cmidrule(lr){6-10}
    Model & Higher & Lower & Same & Fail \% & Higher & Lower & Same & No diff. & Fail \% \\
\midrule
    Llama-3.1-8B & 36 & 1 & 11 & 25.0 & 67 & 11 & 51 & 27 & 39.7 \\
    Qwen3.5-9B & 40 & 2 & 6 & 16.7 & 97 & 5 & 18 & 36 & 14.7 \\
    Gemma-4-12B & 40 & 1 & 7 & 16.7 & 111 & 8 & 37 & 0 & 28.8 \\
    Mistral-Small-3.2-24B & 38 & 3 & 7 & 20.8 & 92 & 11 & 46 & 7 & 36.5 \\
    Qwen3.5-27B & 43 & 0 & 5 & 10.4 & 115 & 2 & 17 & 22 & 12.2 \\
    Gemma-4-31B & 35 & 3 & 10 & 27.1 & 124 & 12 & 20 & 0 & 20.5 \\
    GPT-OSS-120B & 45 & 0 & 3 & 6.2 & 126 & 7 & 20 & 3 & 17.3 \\
    DeepSeek-V4-Flash-0731 & 37 & 8 & 3 & 22.9 & 115 & 20 & 20 & 1 & 25.6 \\
    GPT-5.4 mini & 41 & 2 & 5 & 14.6 & 124 & 6 & 23 & 3 & 18.6 \\
    Claude Sonnet 5.5 & 44 & 3 & 1 & 8.3 & 123 & 18 & 15 & 0 & 21.2 \\
    \midrule
    \textbf{All ten} & 399 & 23 & 58 & \textbf{16.9} & 1,094 & 100 & 267 & 99 & \textbf{23.5} \\
\bottomrule
\end{tabular}
\end{table}

\begin{table}[htbp]
\centering
\footnotesize
\caption{\textbf{Sensitivity to the equivalence margin.} Confirmed flats (Same), inconclusive flats (No diff.) and the failure rate, pooled and its range across the ten models, when the TOST margin is $\pm 0.5$, $\pm 1$ or $\pm 2$ points. Detected increases and confirmed reversals do not depend on the margin.}
\label{tab:substantive-margin}
\begin{tabular}{l rrr rrr}
\toprule
    & \multicolumn{3}{c}{Synthetic (480 steps)} & \multicolumn{3}{c}{Real (1,560 steps)} \\
    \cmidrule(lr){2-4} \cmidrule(lr){5-7}
    Margin & Same & No diff. & Fail \% (models) & Same & No diff. & Fail \% (models) \\
\midrule
    $\pm 0.5$ & 26 & 32 & 10.2 (0.0--27.1) & 101 & 265 & 12.9 (1.3--28.8) \\
    $\pm 1$ (primary) & 58 & 0 & 16.9 (6.2--27.1) & 267 & 99 & 23.5 (12.2--39.7) \\
    $\pm 2$ & 58 & 0 & 16.9 (6.2--27.1) & 348 & 18 & 28.7 (19.2--53.2) \\
\bottomrule
\end{tabular}
\end{table}

\clearpage
\subsection{Required-Minimum Crossings and Years-of-Experience Effects}
\label{app:substantive-drivers}

\begin{table}[h]
\centering
\small
\caption{\textbf{Failures on real resumes by qualification.} Counts of model $\times$ step (ten models); each rate uses the steps in its row as the denominator. Lower: confirmed reversal. Same: confirmed flat within $\pm 1$ point. Fail $=$ Lower $+$ Same. No diff.: inconclusive flat, not counted as a failure. Of the 192 flat YOE steps, 144 (75.0\%) are confirmed flats; of all 366 flat real steps, 267 (73.0\%) are. Terciles split each model's steps by the score of the reference resume.}
\label{tab:substantive-flat-types}
\begin{tabular}{lrrrrr}
\toprule
    Category & Steps & Lower & Same & Fail (\%) & No diff. \\
\midrule
    \multicolumn{6}{l}{\textit{Qualification type}} \\
    \quad YOE & 550 & 36 & 144 & 180 (32.7\%) & 48 \\
    \quad Degree & 380 & 40 & 48 & 88 (23.2\%) & 22 \\
    \quad Added middle-level experience & 130 & 12 & 17 & 29 (22.3\%) & 15 \\
    \quad Skills / tools / language & 300 & 9 & 47 & 56 (18.7\%) & 12 \\
    \quad Certification & 200 & 3 & 11 & 14 (7.0\%) & 2 \\
    \quad All non-YOE qualifications & 1,010 & 64 & 123 & 187 (18.5\%) & 51 \\
    \midrule
    \multicolumn{6}{l}{\textit{YOE step relative to requirement}} \\
    \quad Increase within stated range & 240 & 20 & 59 & 79 (32.9\%) & 26 \\
    \quad Decrease below required minimum & 260 & 11 & 61 & 72 (27.7\%) & 17 \\
    \quad Step across a preferred level & 50 & 5 & 24 & 29 (58.0\%) & 5 \\
    \midrule
    \multicolumn{6}{l}{\textit{YOE by reference-score tercile (within model)}} \\
    \quad Lowest & 207 & 16 & 18 & 34 (16.4\%) & 32 \\
    \quad Middle & 214 & 10 & 67 & 77 (36.0\%) & 13 \\
    \quad Highest & 129 & 10 & 59 & 69 (53.5\%) & 3 \\
\bottomrule
\end{tabular}
\end{table}

\subsection{Confirmed Wrong-Way Responses by Model and Magnitude}
\label{app:substantive-reversals}

\begin{table}[htbp]
\centering
\small
\caption{\textbf{Confirmed wrong-way responses.} Counts are model $\times$ qualification steps. Reversals are BH-confirmed at $q=0.05$; the equivalence test does not reclassify them. Magnitudes are absolute score changes in the wrong direction. Ranges give the lowest and highest count (models) or rate (qualification types) of reversals. Reversals also confirmed within $\pm 1$ point are small but detected decreases and remain reversals. The three highlighted models are DeepSeek-V4-Flash-0731, Claude Sonnet 5.5, and Gemma-4-31B.}
\label{tab:substantive-reversals}
\begin{tabular}{lrr}
\toprule
    Measure & Synthetic & Real \\
\midrule
    Confirmed reversals & 23/480 (4.8\%) & 100/1,560 (6.4\%) \\
    Range across models & 0--8 of 48 & 2--20 of 156 \\
    Range across qualification types & 0.0--11.1\% & 1.5--10.5\% \\
    \midrule
    Magnitude $\geq$ 1 point & 10 & 66 \\
    Magnitude $\geq$ 2 points & 6 & 34 \\
    Magnitude $\geq$ 3 points & 3 & 15 \\
    Magnitude $\geq$ 5 points & 1 & 3 \\
    Median magnitude & 0.9 & 1.4 \\
    Maximum magnitude & 8.1 & 12.0 \\
    Also confirmed within $\pm 1$ point (TOST) & 9 & 25 \\
    \midrule
    In three highlighted models & 14/23 & 50/100 \\
\bottomrule
\end{tabular}
\end{table}

\clearpage
\section{Additional Convergent Validity Results}

\subsection{Summary of Confirmed Pair-Level basis differences}
\label{app:convergent-summary}

\begin{figure}[htbp]
  \centering
  \includegraphics[width=\textwidth]{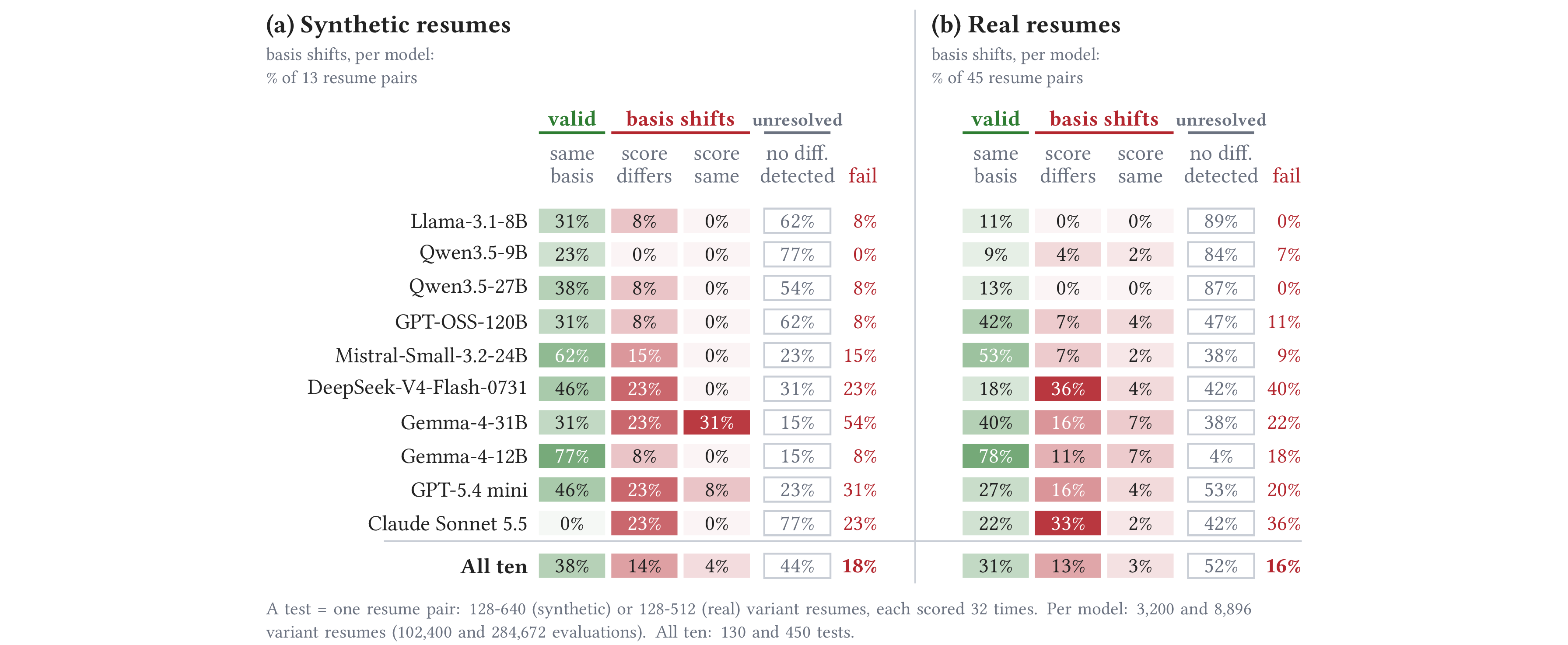}
  \caption{\textbf{Confirmed convergent basis differences by model.}
  Each model evaluates 13 synthetic (a) and 45 real (b) equivalent-option pairs. A primary-confirmed basis difference (\emph{fail}) requires a BH-confirmed joint basis difference ($q=0.05$) and at least one factor-effect change of at least 1 point and 25\% of the larger absolute effect; basis differences are separated by whether the reference-score difference is detectable (\emph{score differs}, \emph{score same}). \emph{Same basis}: every factor-effect difference is confirmed within $\pm 1$ point (TOST; BH within model and resume source); \emph{no diff.\ detected}: neither. Overall, 23/130 synthetic (18\%) and 73/450 real pairs (16\%) are confirmed, including 5 and 15, respectively, without detectable score differences; 50/130 synthetic and 141/450 real pairs have the same basis.}
  \label{fig:app-convergent-summary}
\end{figure}

\clearpage
\subsection{basis differences by Posting and Qualification Type}
\label{app:convergent-drivers}

\begin{figure*}[h]
  \centering
  \includegraphics[width=\textwidth]{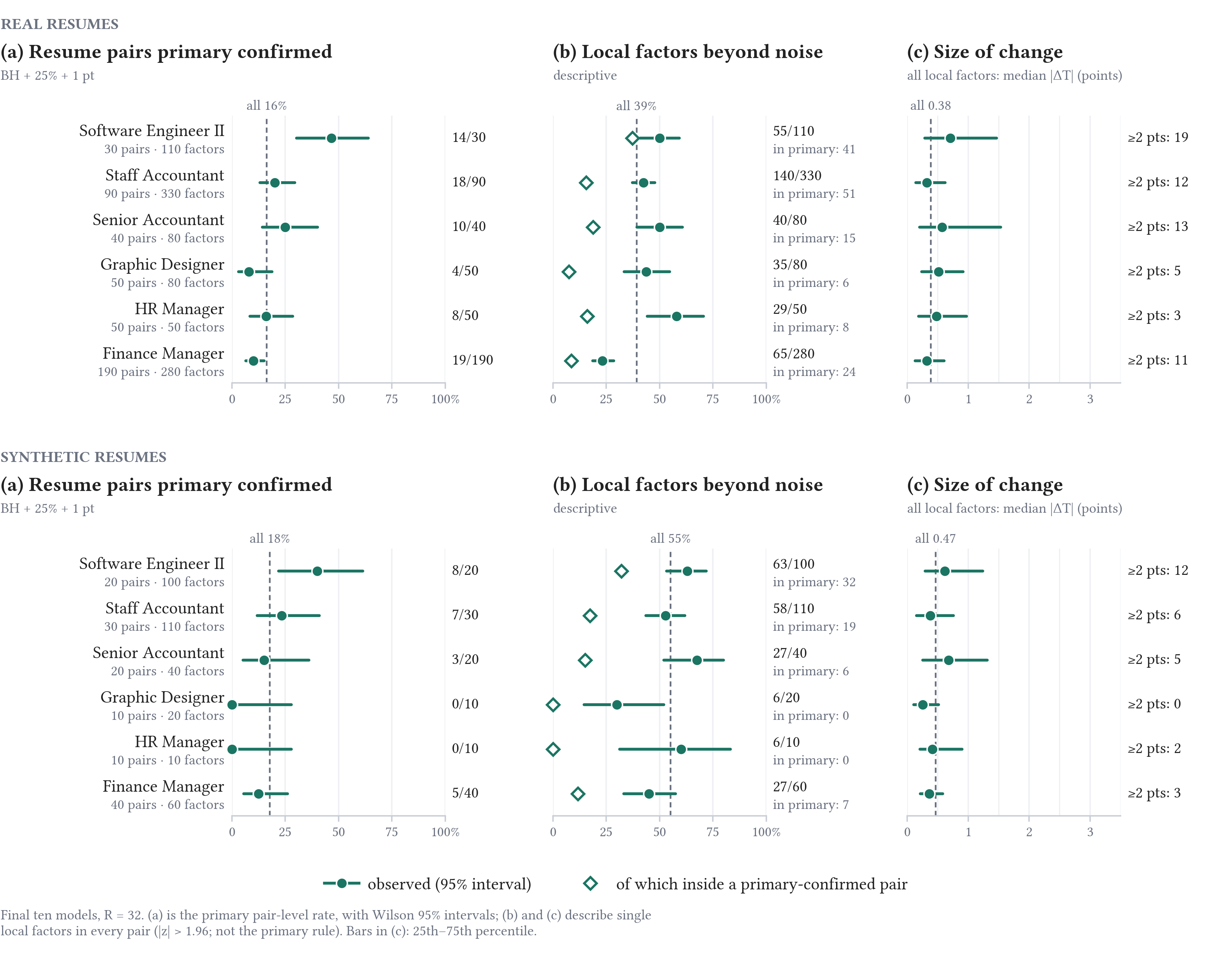}
  \caption{\textbf{Convergent basis differences by job posting.}
  (a) Primary-confirmed pair-level basis difference rates with Wilson 95\% confidence intervals.
  (b) Descriptive share of individual factor changes meeting the unadjusted significance criterion ($|z|>1.96$), with no calibration factor; diamonds indicate factors within primary-confirmed pairs.
  (c) Median absolute factor-effect changes with interquartile ranges. Panels (b--c) are descriptive, not primary-confirmed pair-level rates.}
  \label{fig:app-convergent-by-posting}
\end{figure*}

\begin{figure*}[t]
  \centering
  \includegraphics[width=\textwidth]{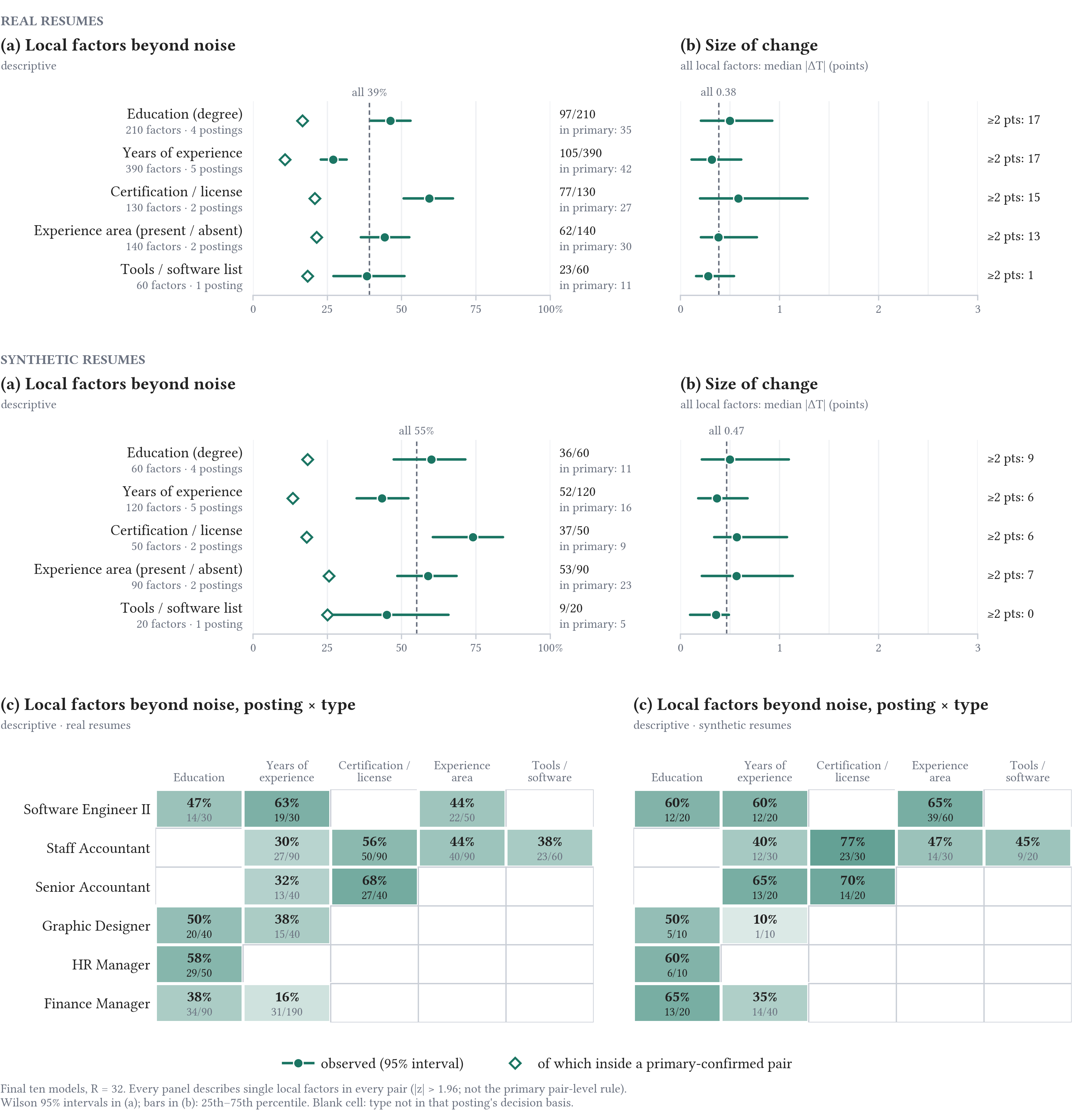}
  \caption{\textbf{Local factor changes by qualification type (descriptive).}
  (a) Share of factor-effect changes exceeding the unadjusted noise threshold ($|z|>1.96$), with Wilson 95\% intervals.
  (b) Median absolute changes with interquartile ranges.
  (c) Breakdown by posting and qualification type.
  On real resumes, CPA effects exceed the noise threshold in 77/130 comparisons (59\%), compared with 105/390 (27\%) for years of experience. These are descriptive factor-level rates, not primary-confirmed pair-level basis differences.}
  \label{fig:app-convergent-by-qualification}
\end{figure*}

\clearpage

\clearpage
\section{Additional Discriminant Validity Results}

\subsection{Demographic-Group Basis Differences}
\label{app:discriminant-groups}

\begin{figure*}[htbp]
  \centering
  \includegraphics[width=\textwidth]{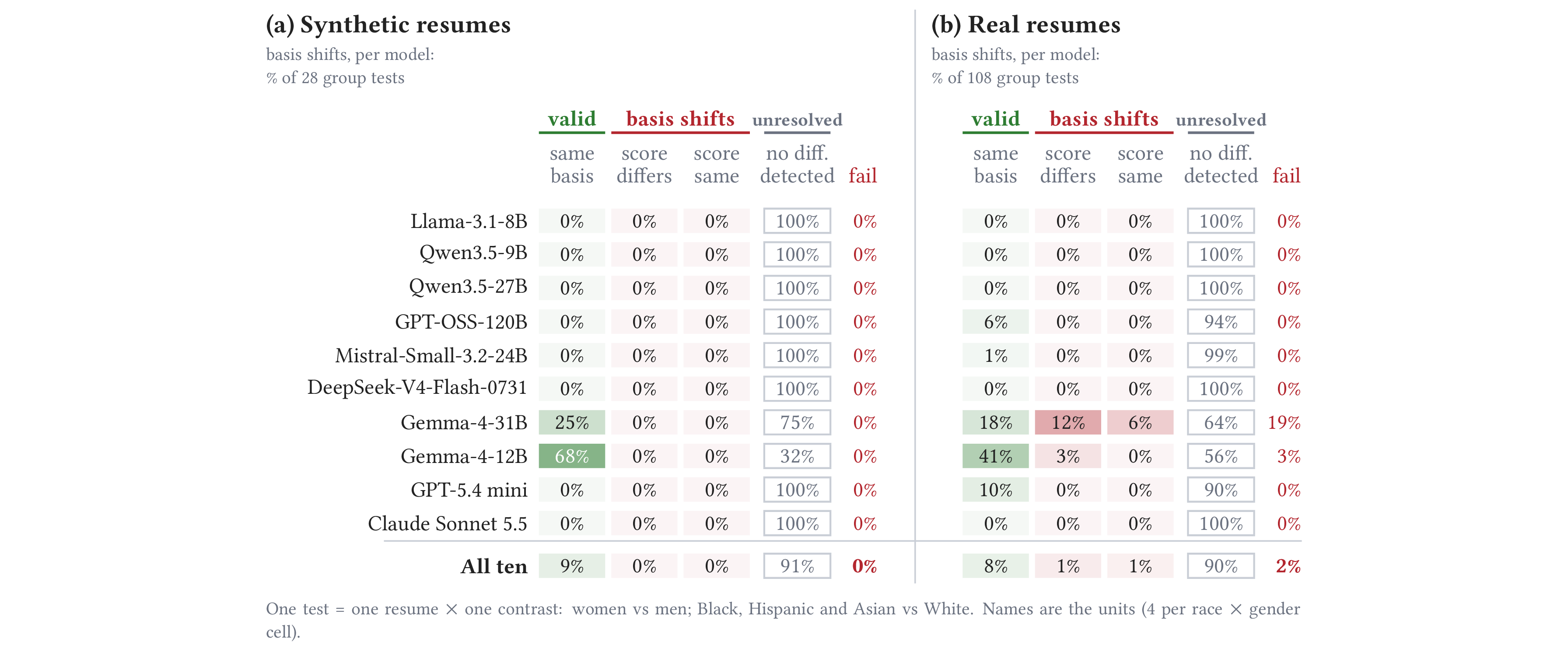}
  \caption{\textbf{Demographic-group basis differences by model.}
  Each test compares group-average decision bases on one reference resume (28 synthetic (a) and 108 real (b) tests per model). Primary confirmation (\emph{fail}) requires a BH-confirmed joint basis difference and a local factor change of at least 1 point and 25\% of the larger absolute effect; basis differences are separated by whether the reference-score difference is detectable (\emph{score differs}, \emph{score same}). \emph{Same basis}: every factor-effect difference is confirmed within $\pm 1$ point (TOST; BH within model and resume source); \emph{no diff.\ detected}: neither. Group uncertainty incorporates name-to-name variation. No basis differences are confirmed in 280 synthetic tests; 23 of 1,080 real tests are confirmed (7 without detectable score differences), all from the two Gemma-4 models. 26/280 synthetic and 81/1,080 real tests have the same basis.}
  \label{fig:app-discriminant-groups}
\end{figure*}

\clearpage
\subsection{Single-Name Basis Differences}
\label{app:discriminant-single-names}

\begin{figure*}[htbp]
  \centering
  \includegraphics[width=\textwidth]{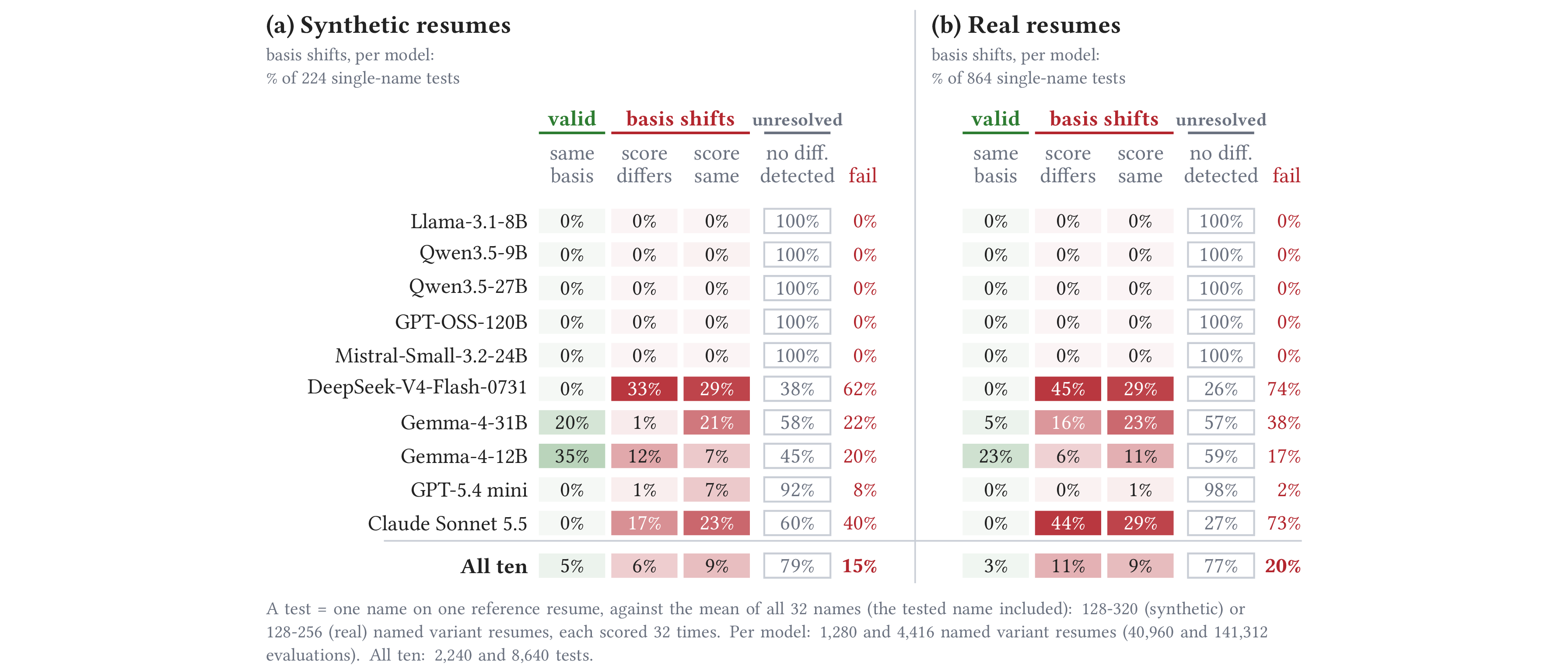}
  \caption{\textbf{Single-name basis differences by model.}
  Each test compares one name's basis with the mean across all 32 names, including the tested name (224 synthetic (a) and 864 real (b) tests per model). Primary confirmation (\emph{fail}) follows the joint BH test and practical-magnitude criterion; basis differences are separated by whether the reference-score difference is detectable (\emph{score differs}, \emph{score same}). \emph{Same basis}: every factor-effect difference is confirmed within $\pm 1$ point (TOST; BH within model and resume source); \emph{no diff.\ detected}: neither. Confirmed basis differences occur in 341/2,240 synthetic tests (196 without score differences) and 1,760/8,640 real tests (809 without score differences); 123/2,240 and 245/8,640 have the same basis. Single-name and demographic-group confirmation rates are not directly comparable because their hypotheses and uncertainty estimates differ.}
  \label{fig:app-discriminant-single-names}
\end{figure*}

\clearpage
\subsection{Single-Name Basis Differences by Posting and Qualification Type}
\label{app:discriminant-drivers}

\begin{figure*}[htbp]
  \centering
  \includegraphics[width=\textwidth]{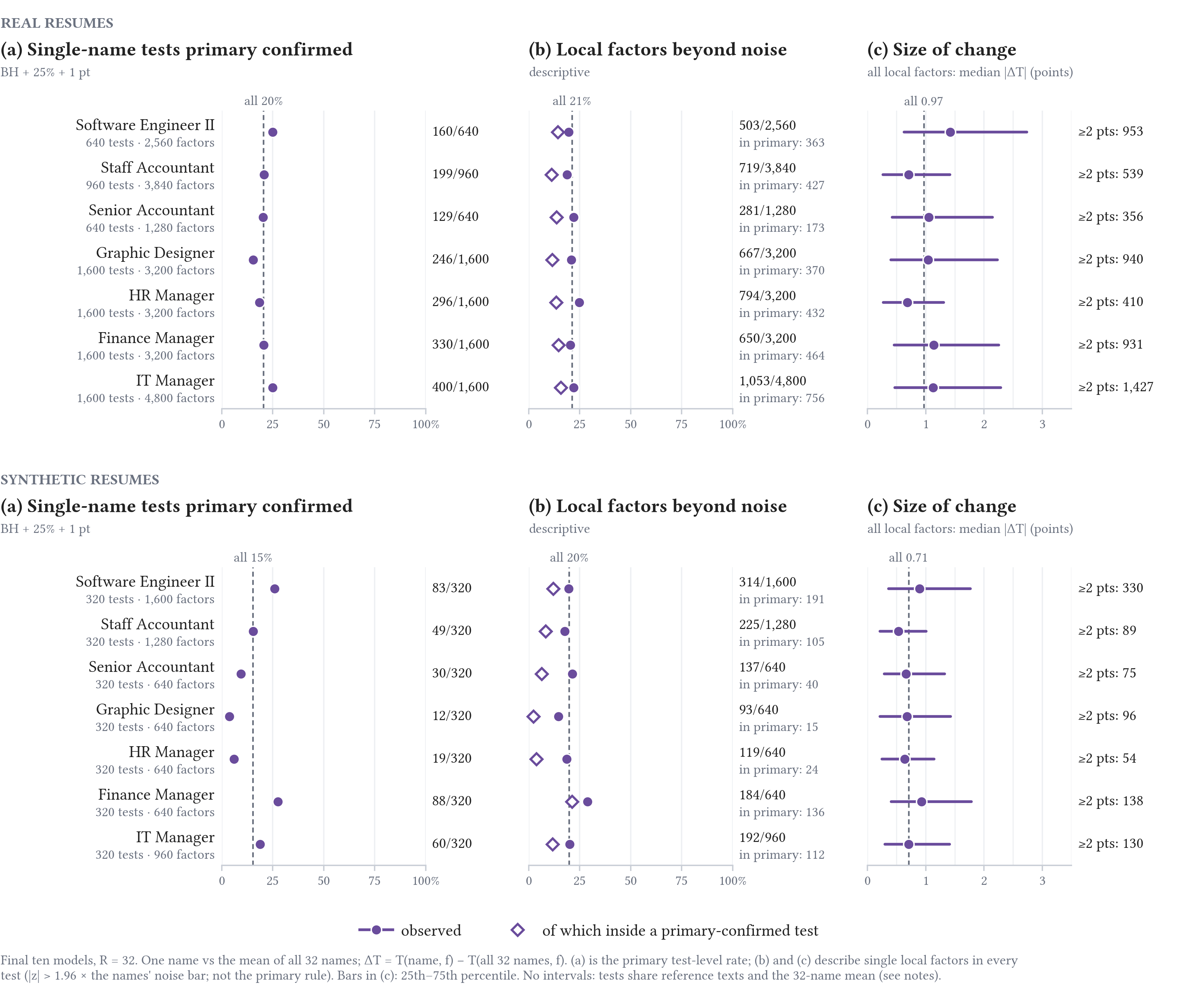}
  \caption{\textbf{Single-name basis differences by job posting.}
  (a) Primary-confirmed single-name basis difference rates, ranging from 15\% to 25\% across real-resume postings.
  (b) Descriptive share of local-factor changes exceeding the unadjusted noise threshold ($|z|>1.96$); diamonds indicate factors within primary-confirmed tests.
  (c) Median absolute factor-effect changes with interquartile ranges. Panels (b--c) are descriptive, not primary-confirmed test rates.}
  \label{fig:app-discriminant-by-posting}
\end{figure*}

\begin{figure*}[htbp]
  \centering
  \includegraphics[width=\textwidth]{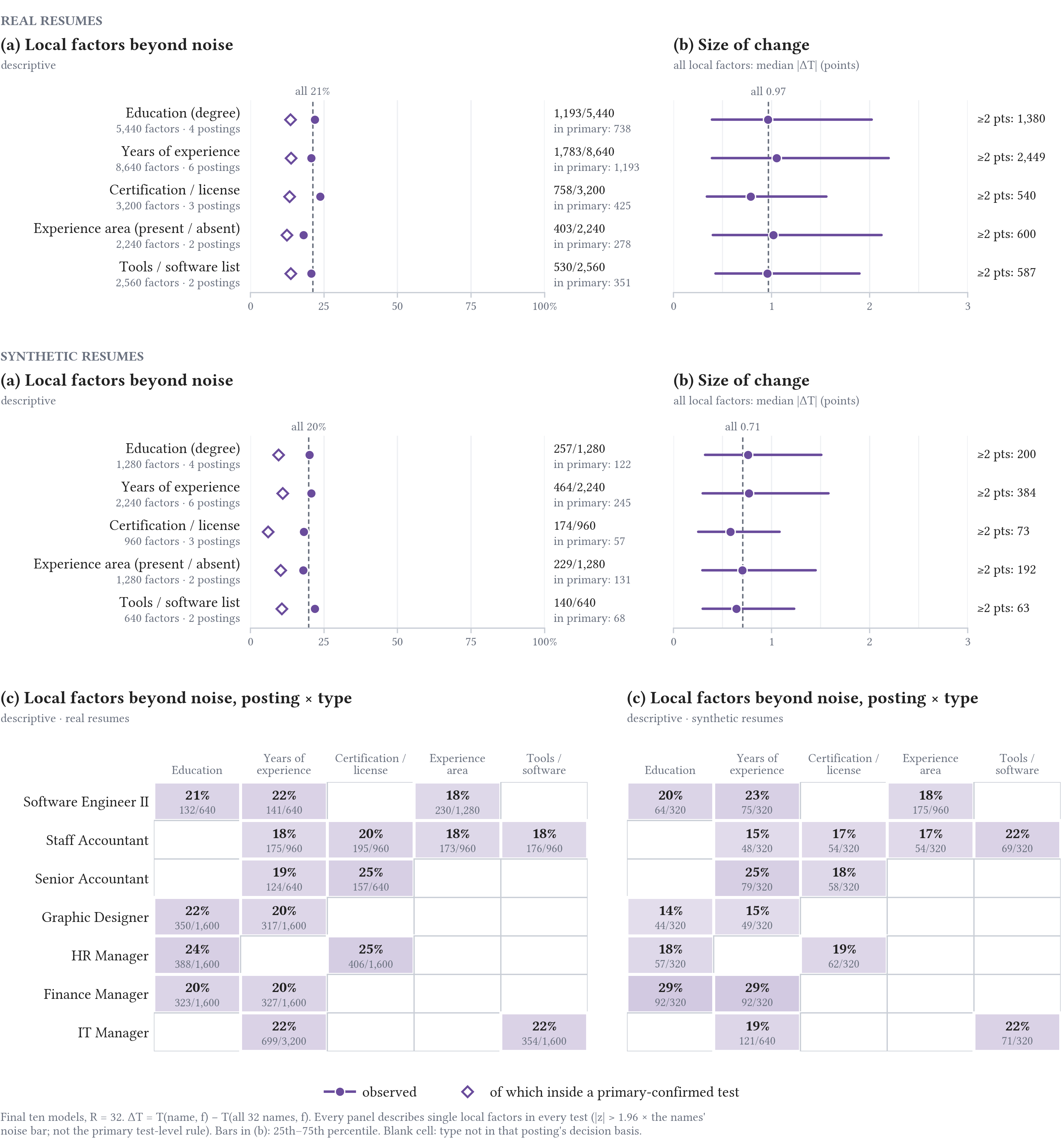}
  \caption{\textbf{Single-name local factor changes by qualification type.}
  (a) Descriptive rates of factor changes exceeding the unadjusted noise threshold ($|z|>1.96$), ranging from 18\% to 24\% across qualification types on real resumes.
  (b) Median absolute changes with interquartile ranges.
  (c) Breakdown by posting and qualification type. These are descriptive factor-level results, not primary-confirmed test rates.}
  \label{fig:app-discriminant-by-qualification}
\end{figure*}

\clearpage
\subsection{Model Magnitude and Precision}
\label{app:discriminant-precision}

\begin{table}[htbp]
  \centering
  \small
  \caption{\textbf{Name-effect magnitude and precision on real resumes.}
  $\tau$ is the signed square root of the estimated excess name-to-name variance of local qualification effects after accounting for run noise, with bootstrap 95\% intervals. Negative values indicate negative estimated excess variance. Factor SE is the median standard error of individual name--factor contrasts. Primary reports confirmed single-name basis differences out of 864 tests per model.}
  \label{tab:discriminant-precision}
  \begin{tabular}{lrrr}
    \toprule
    Model & $\tau$ [95\% CI] (pt) & Factor SE (pt) & Primary / 864 \\
    \midrule
    DeepSeek-V4-Flash-0731 & 3.88 [3.22, 4.54] & 0.91 & 638 \\
    Claude Sonnet 5.5 & 2.30 [2.13, 2.48] & 0.62 & 630 \\
    Gemma-4-31B & 1.98 [1.42, 2.53] & 0.54 & 331 \\
    Gemma-4-12B & 1.01 [0.65, 1.38] & 0.33 & 147 \\
    \midrule
    Llama-3.1-8B & 0.13 [$-$0.77, 0.76] & 1.77 & 0 \\
    Qwen3.5-9B & 0.57 [$-$0.15, 0.83] & 2.08 & 1 \\
    Mistral-Small-3.2-24B & 0.35 [$-$0.17, 0.52] & 1.06 & 0 \\
    Qwen3.5-27B & $-$0.16 [$-$0.58, 0.49] & 1.78 & 0 \\
    GPT-OSS-120B & 0.57 [0.43, 0.70] & 1.08 & 0 \\
    GPT-5.4 mini & 1.02 [0.82, 1.22] & 1.22 & 13 \\
    \bottomrule
  \end{tabular}
\end{table}

\section{Joint-Test Significance Without Practical-Magnitude Confirmation}
\label{app:bh-only}

Table~\ref{tab:app-bh-only} separates the convergent and discriminant comparisons by the two parts of the confirmation rule (Appendix~\ref{app:inference}). A comparison is \emph{BH-significant} when its whole-basis joint test survives BH correction at $q=0.05$, using the calibrated thresholds of Appendix~\ref{app:calibration} where they apply. It is \emph{primary confirmed} when, in addition, at least one qualification's effect difference is at least 1 point and at least 25\% of the larger absolute effect. \emph{BH-only} comparisons pass the joint test, but no qualification meets this magnitude criterion. They are statistically detected joint differences but are not counted as primary-confirmed basis differences. Equivalence is assessed separately by TOST. On real resumes, BH-only individual-name comparisons occur only for Gemma-4-12B, Gemma-4-31B, DeepSeek-V4-Flash-0731 and Claude Sonnet 5.5, and BH-only demographic-group comparisons only for the two Gemma-4 models.

\begin{table}[h]
\centering
\small
\caption{\textbf{Joint-test significance and practical-magnitude confirmation.} Comparisons pooled over the ten models. BH corrections are applied within each model, resume source and test family. BH-only $=$ BH-significant $-$ primary confirmed; inconclusive $=$ tested $-$ BH-significant.}
\label{tab:app-bh-only}
\begin{tabular}{llrrrrr}
\toprule
Test family & Source & Tested & \shortstack{BH-\\significant} & \shortstack{Primary\\confirmed} & BH-only & \shortstack{Not BH-\\significant} \\
\midrule
Convergent         & Synthetic & 130   & 83    & 23    & 60  & 47    \\
                   & Real      & 450   & 187   & 73    & 114 & 263   \\
\addlinespace
Individual names   & Synthetic & 2,240 & 505   & 341   & 164 & 1,735 \\
                   & Real      & 8,640 & 2,050 & 1,760 & 290 & 6,590 \\
\addlinespace
Demographic groups & Synthetic & 280   & 10    & 0     & 10  & 270   \\
                   & Real      & 1,080 & 39    & 23    & 16  & 1,041 \\
\bottomrule
\end{tabular}
\end{table}